\documentclass[journal]{IEEEtran}
\usepackage{amsmath,amsfonts}
\usepackage{algorithmic}
\usepackage{algorithm}
\usepackage{array}
\usepackage[caption=false,font=footnotesize,labelfont=rm,textfont=rm]{subfig}
\usepackage{textcomp}
\usepackage{stfloats}
\usepackage{url}
\usepackage{verbatim}
\usepackage{graphicx}
\usepackage{cite}
\usepackage{amssymb}
\usepackage{bm}
\usepackage{booktabs}
\usepackage{multirow}
\usepackage[table,xcdraw]{xcolor}
\usepackage{makecell}
\usepackage{threeparttable}
\usepackage[hidelinks]{hyperref}

\begin{document}

\title{PART++: A Physics-Aware Spatiotemporal Radar Transformer for Class-Agnostic Moving-Object Detection}

\ifdefined\PARTAnonymous
\author{}
\else
\author{Yinghao Sun, Shuguang Li, Jinliang Shao, Tieshan Li,~\IEEEmembership{Senior Member,~IEEE}}
\fi

\maketitle

\begin{abstract}

Incomplete annotations and sparse radar returns make it difficult to
detect rare moving objects and estimate their motion. We present PART++,
a spatiotemporal extension of the Physics-Aware Radar Transformer (PART).
This fully sparse radar-only model estimates object existence, a
representative surface point, and ground-plane velocity across object
categories. PART++ initializes object queries from clusters of returns with
similar positions and velocities. Doppler consistency and
radar cross section (RCS) guide how each query weights returns for velocity estimation
and surface localization. Randomly masking annotated boxes and assigning
soft existence targets reduce reliance on exhaustive annotations. PART++
calibrates tangential velocity from cluster displacement across sweeps and
uses the refined velocities to extrapolate historical query positions for
causal attention. With about 1.2 million parameters, PART++ achieves
class-agnostic average precision (CA-AP) of $0.8896$ on nuScenes with
conventional radar and $0.8286$ on View-of-Delft (VoD) with
four-dimensional (4D) radar. Relative to single-frame PART,
PART++ reduces mean average velocity error (mAVE) by $5.7\%$ on nuScenes
and by $30.4\%$ on VoD. Quantitative results show robust detection at
night, in rain, and under varying degrees of occlusion, while qualitative
examples on both datasets show detections of unannotated moving objects.
Code and pretrained model weights will be publicly available at
\url{https://github.com/sunyinghao-uestc/PART}.

\end{abstract}

\begin{IEEEkeywords}
Class-agnostic detection, physics-aware learning,
radar-only perception, radar transformer, spatiotemporal motion refinement.
\end{IEEEkeywords}

\begin{figure*}[!t]
\centering
\captionsetup[subfloat]{justification=centering}
\subfloat[Side view of a powered wheelchair~user.]{
    \includegraphics[width=0.24\linewidth]{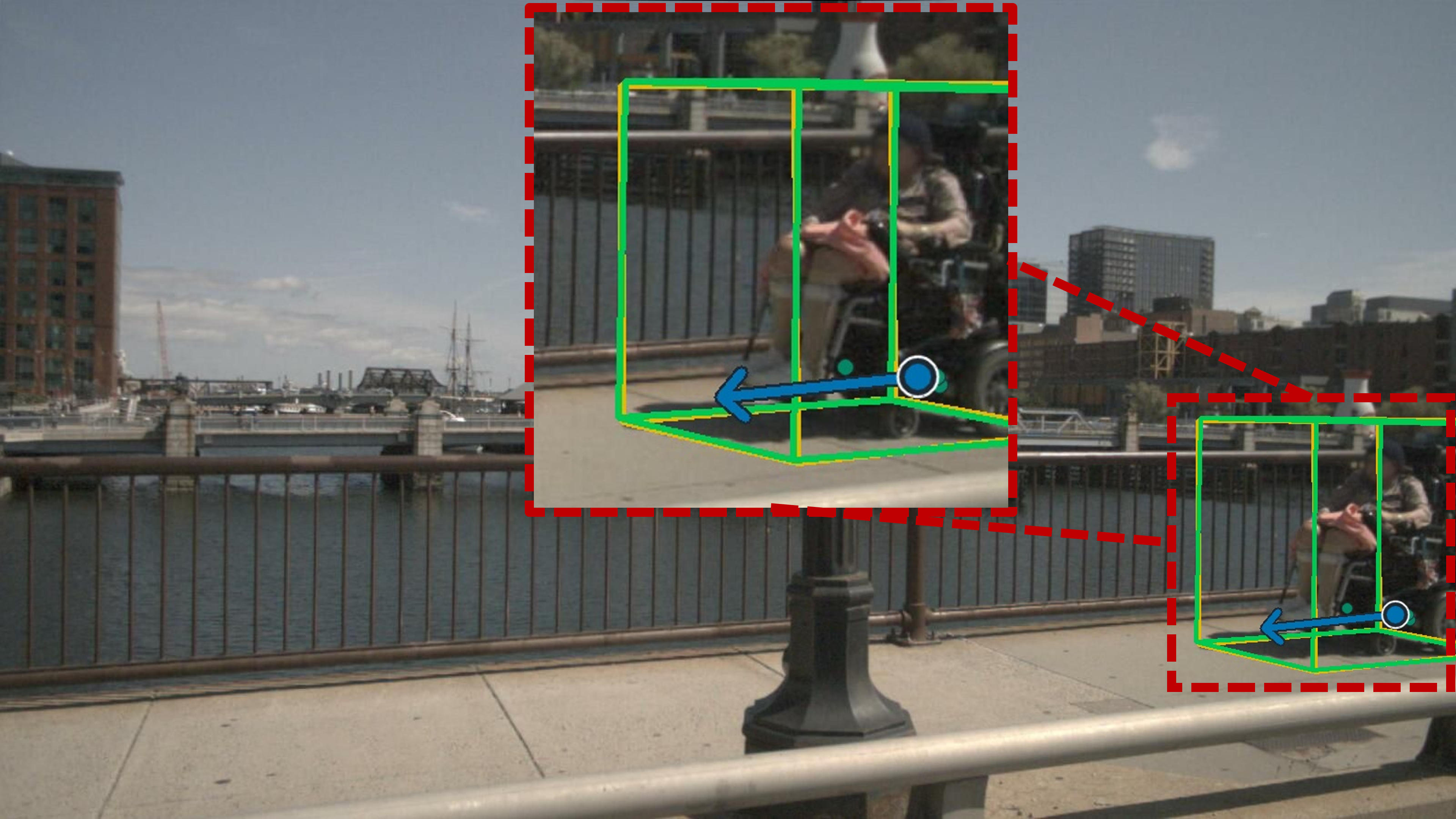}}
\hfill
\subfloat[Front view of a powered wheelchair~user.]{
    \includegraphics[width=0.24\linewidth]{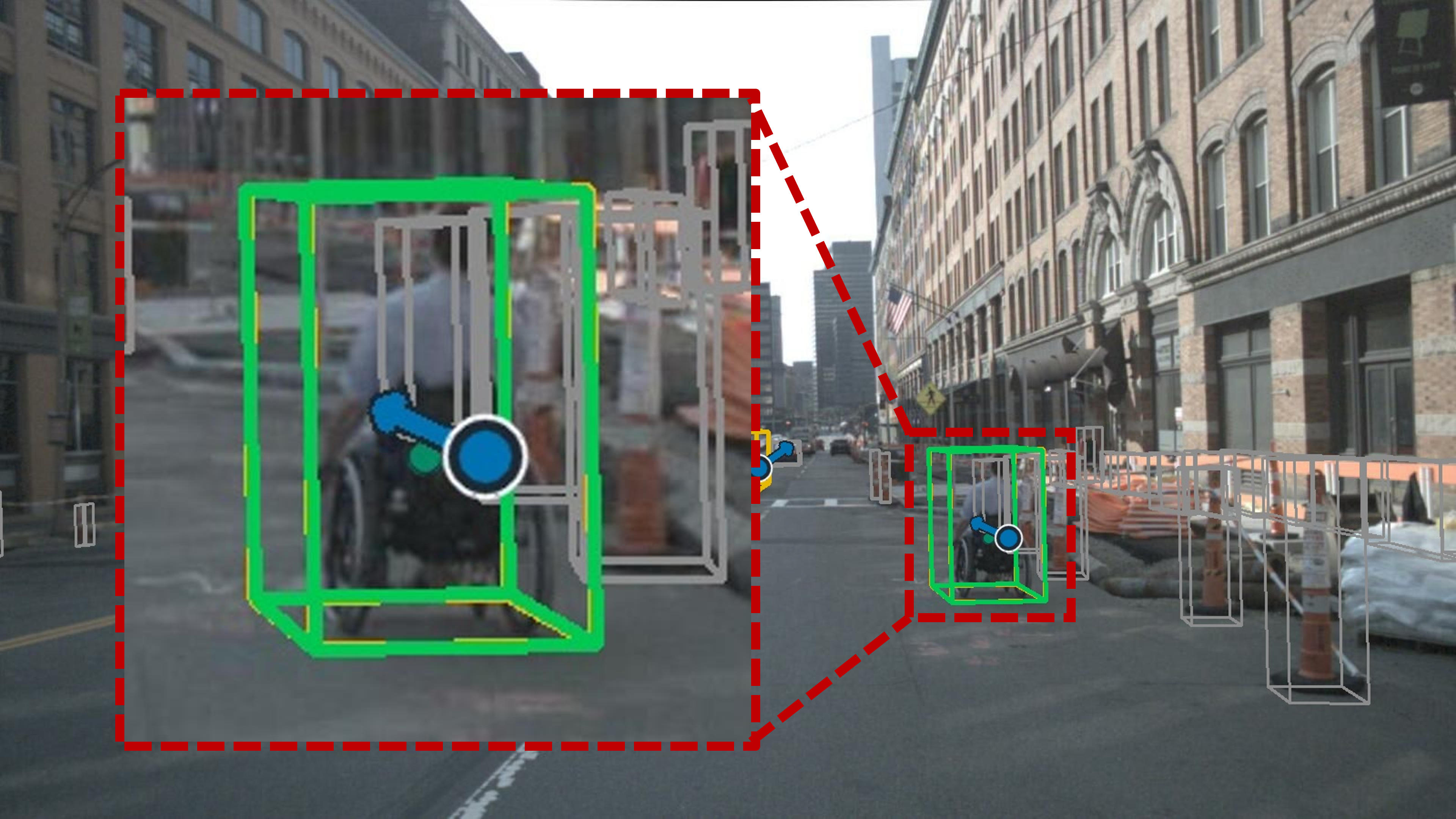}}
\hfill
\subfloat[Rider on a personal mobility device behind a guardrail.]{
    \includegraphics[width=0.24\linewidth]{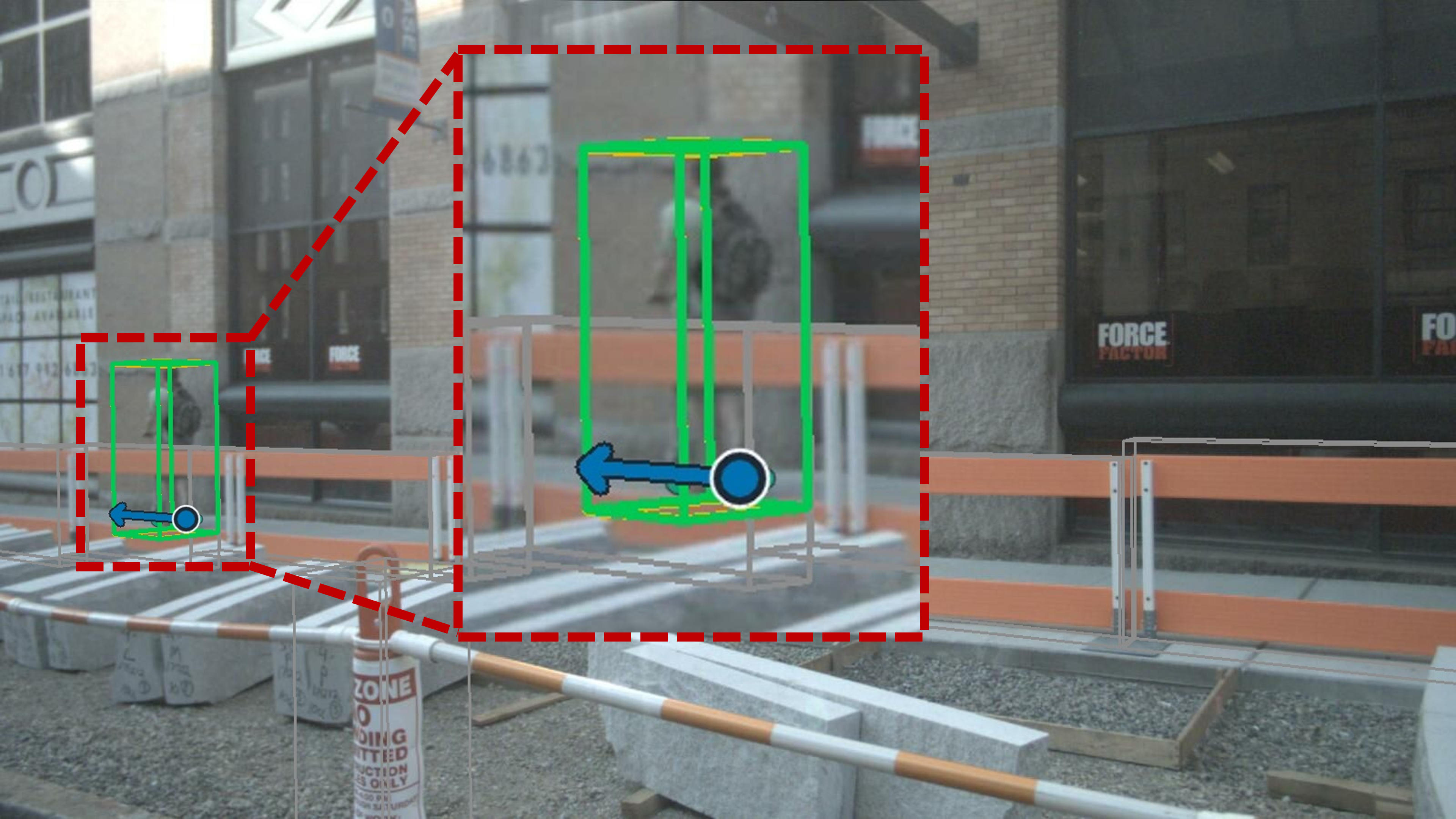}}
\hfill
\subfloat[Pedestrian walking a dog at night.]{
    \includegraphics[width=0.24\linewidth]{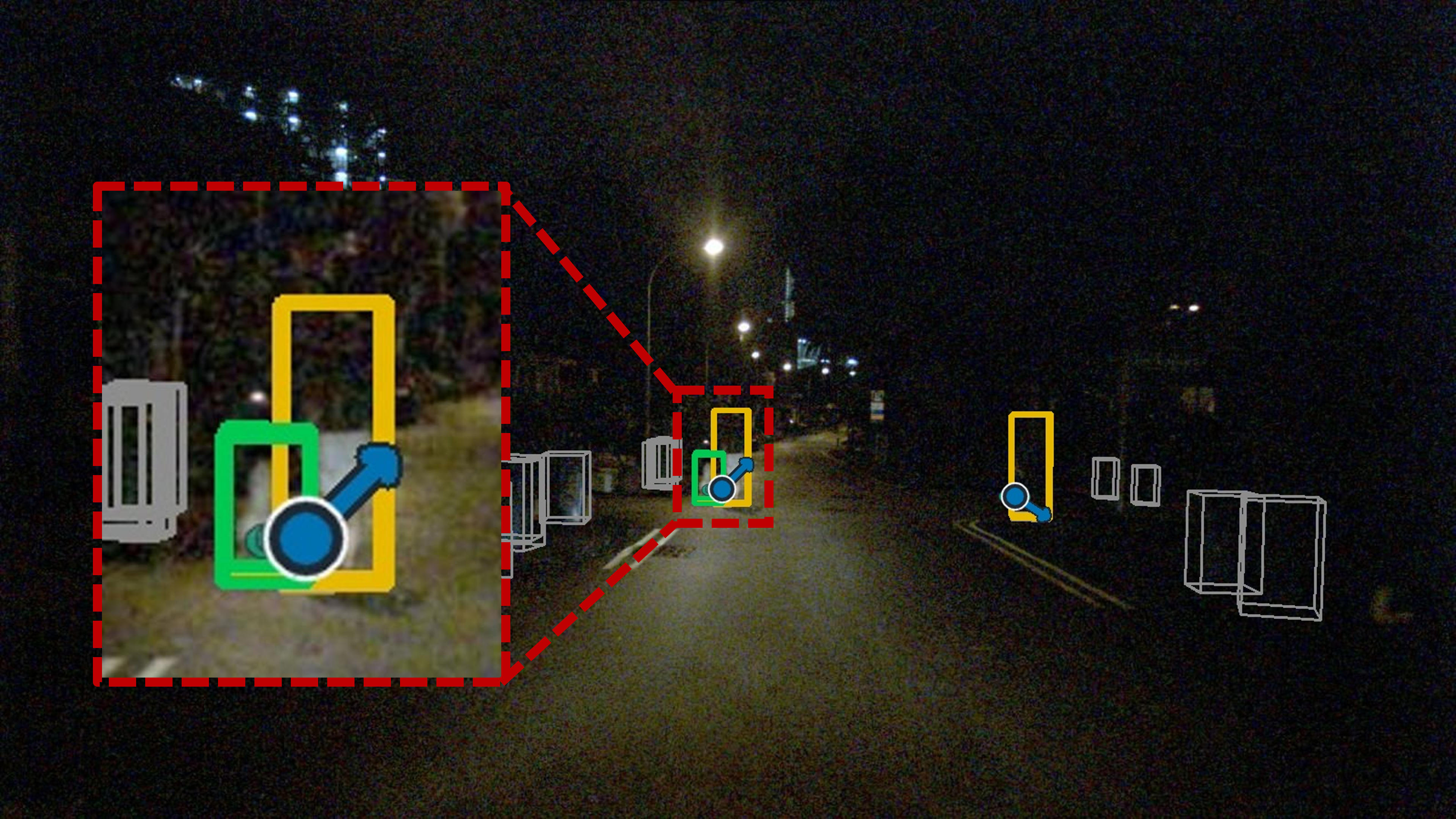}}
\\[-1.2ex]
\subfloat[Severely occluded crossing vehicle.]{
    \includegraphics[width=0.24\linewidth]{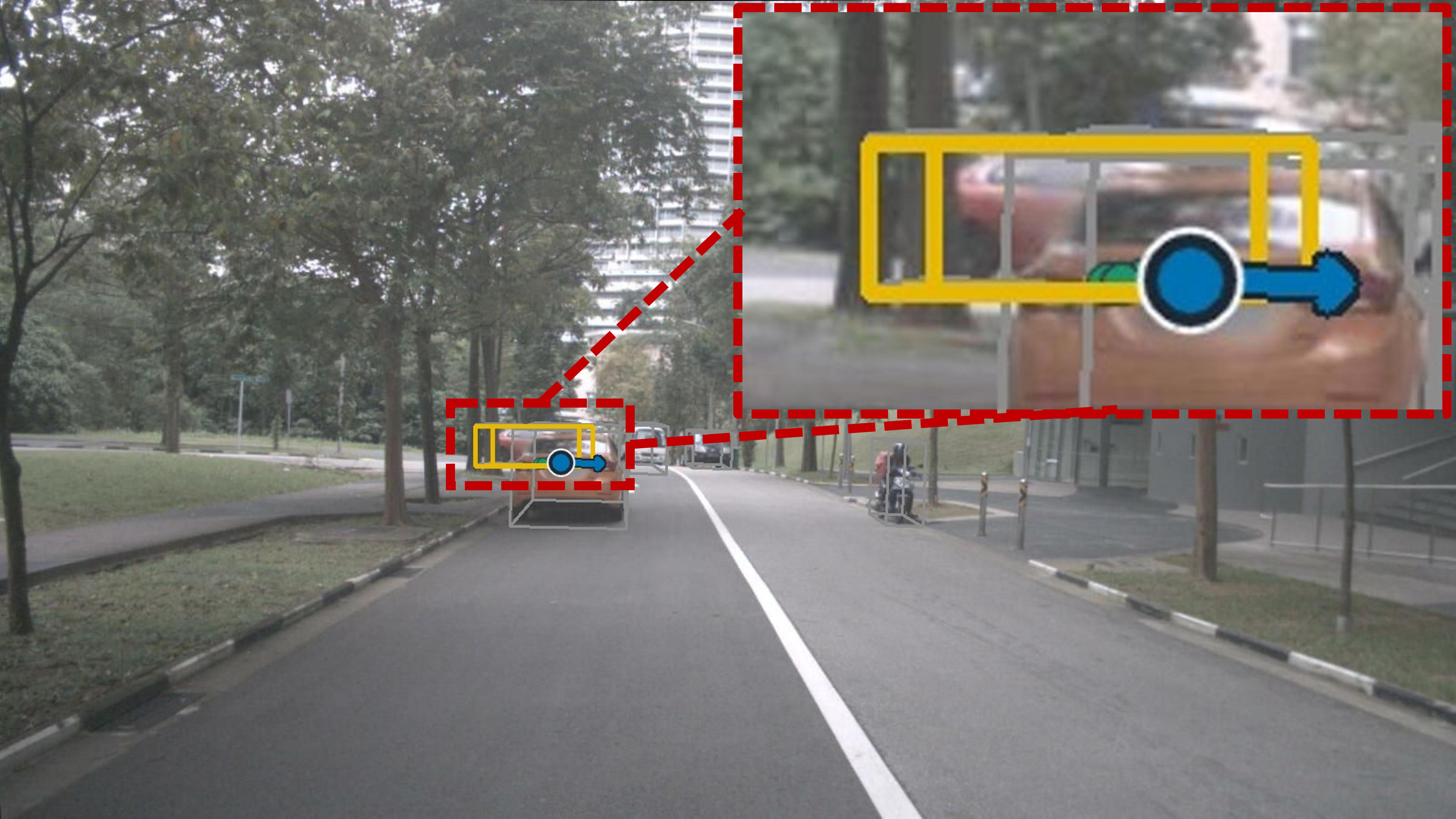}}
\hfill
\subfloat[Severely occluded moving vehicle.]{
    \includegraphics[width=0.24\linewidth]{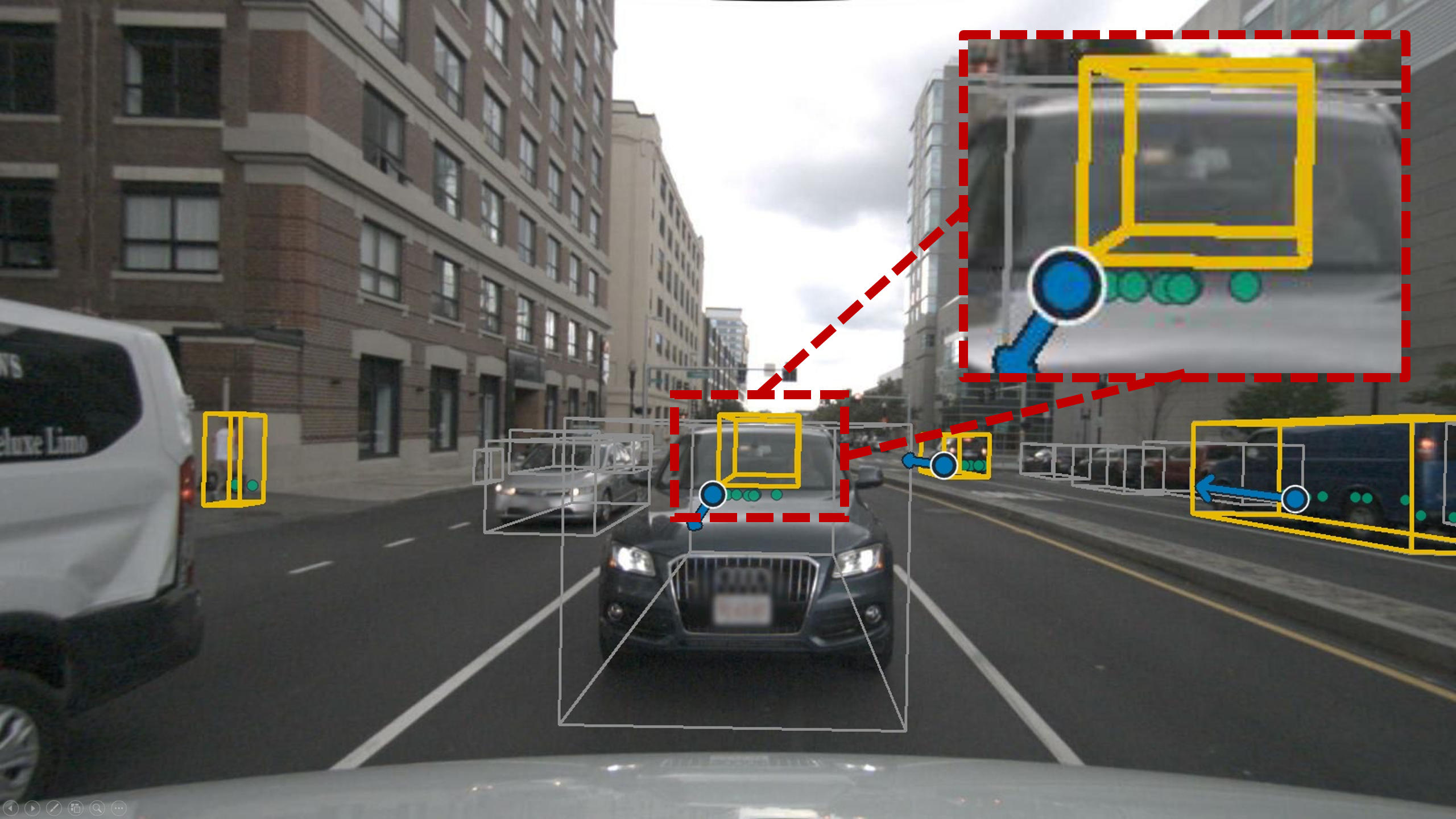}}
\hfill
\subfloat[Vehicle in headlight glare on a~rainy~night.]{
    \includegraphics[width=0.24\linewidth]{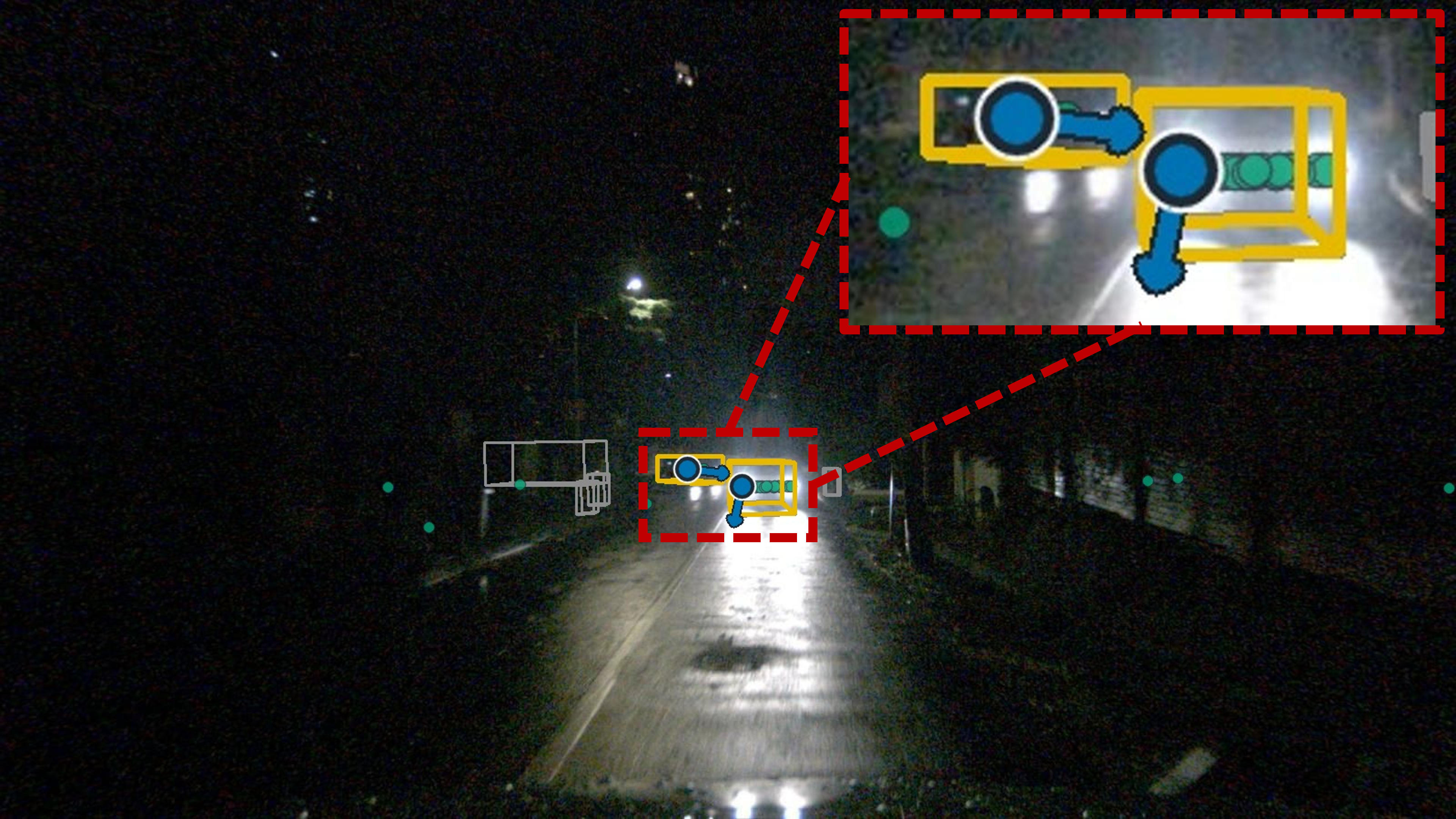}}
\hfill
\subfloat[Occluded crossing vehicle at night.]{
    \includegraphics[width=0.24\linewidth]{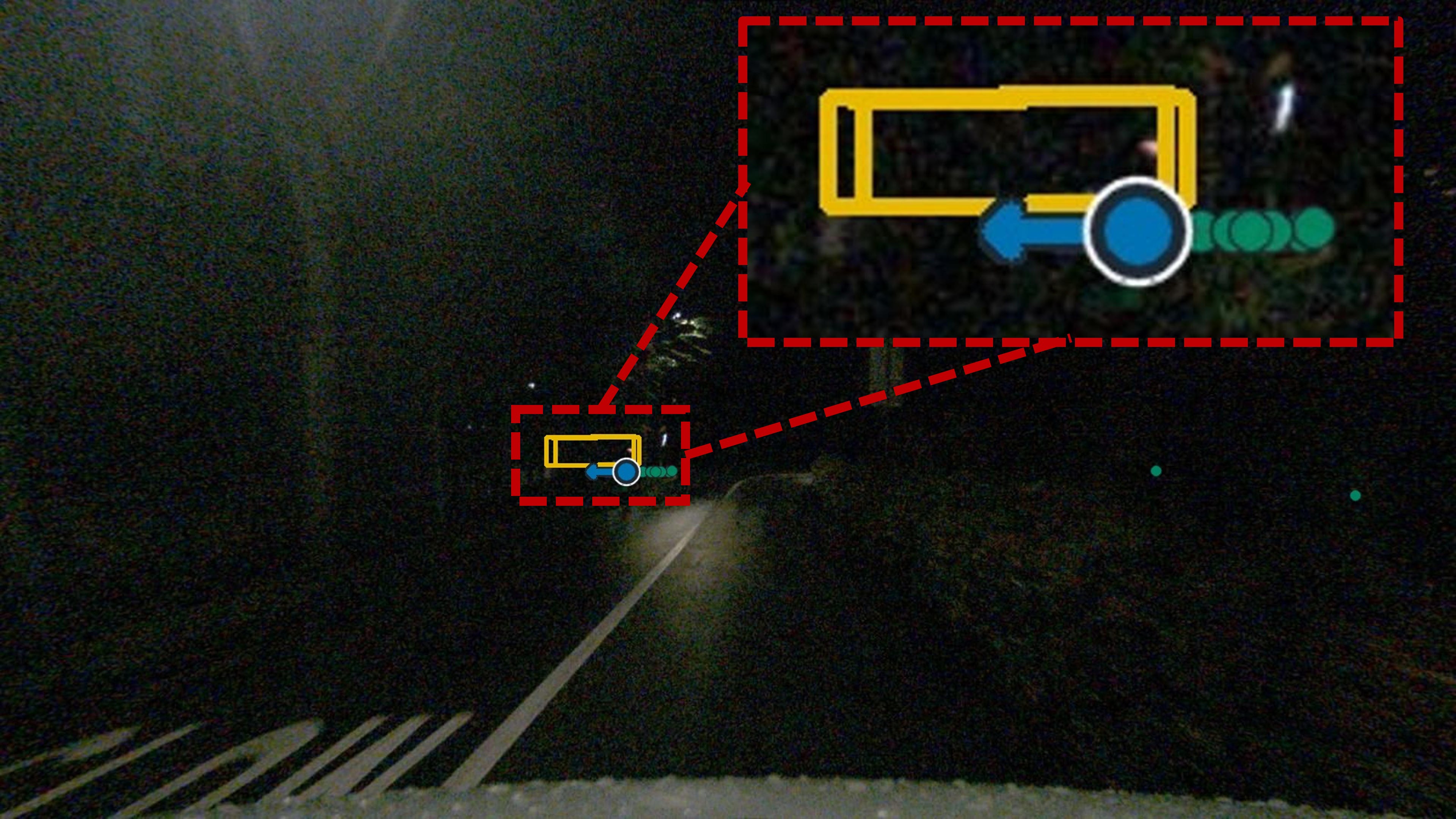}}
\\[-1.2ex]
\subfloat[Unannotated vehicle in rain.]{
    \includegraphics[width=0.24\linewidth]{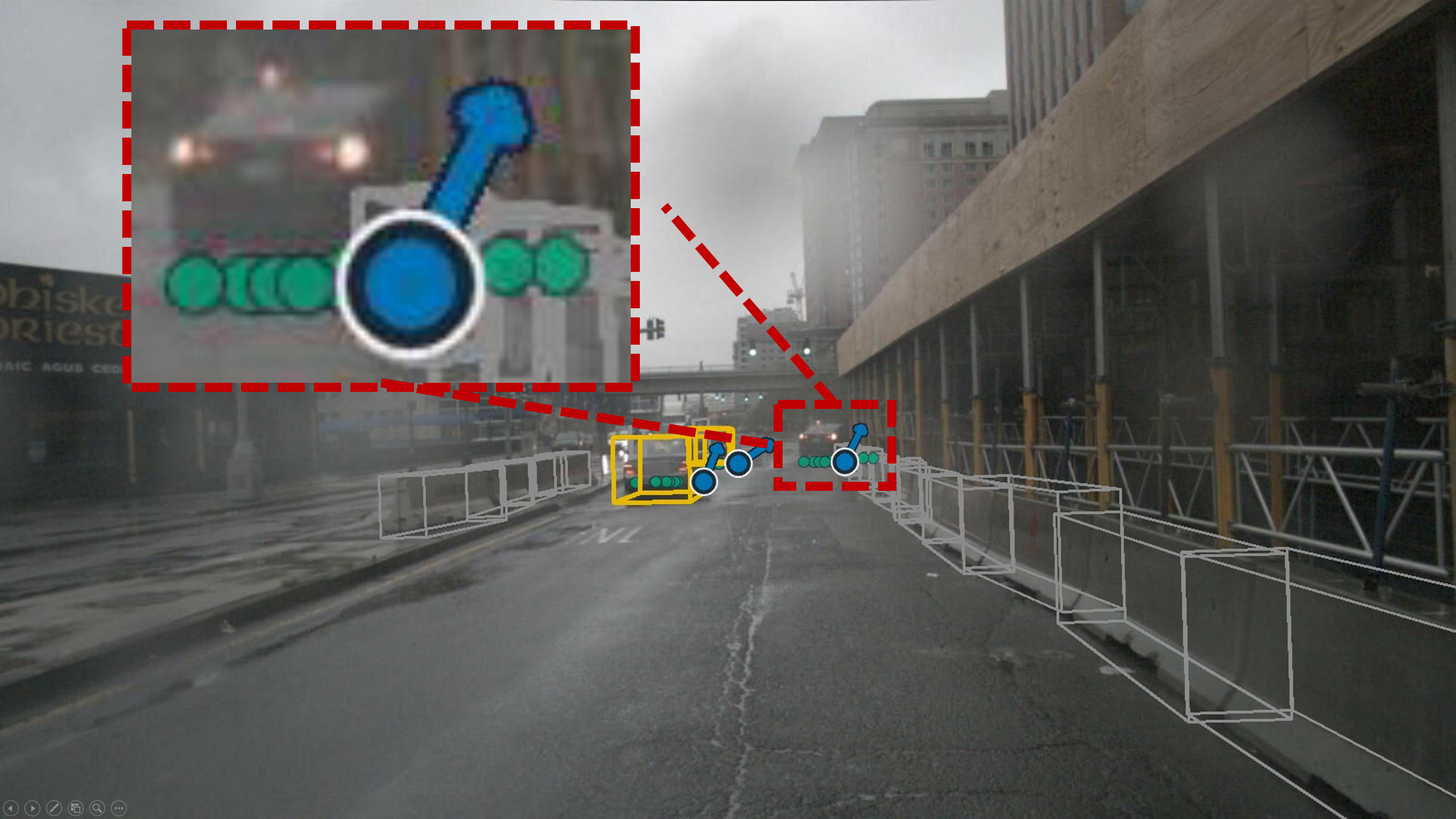}}
\hfill
\subfloat[Unannotated vehicle under headlight~glare.]{
    \includegraphics[width=0.24\linewidth]{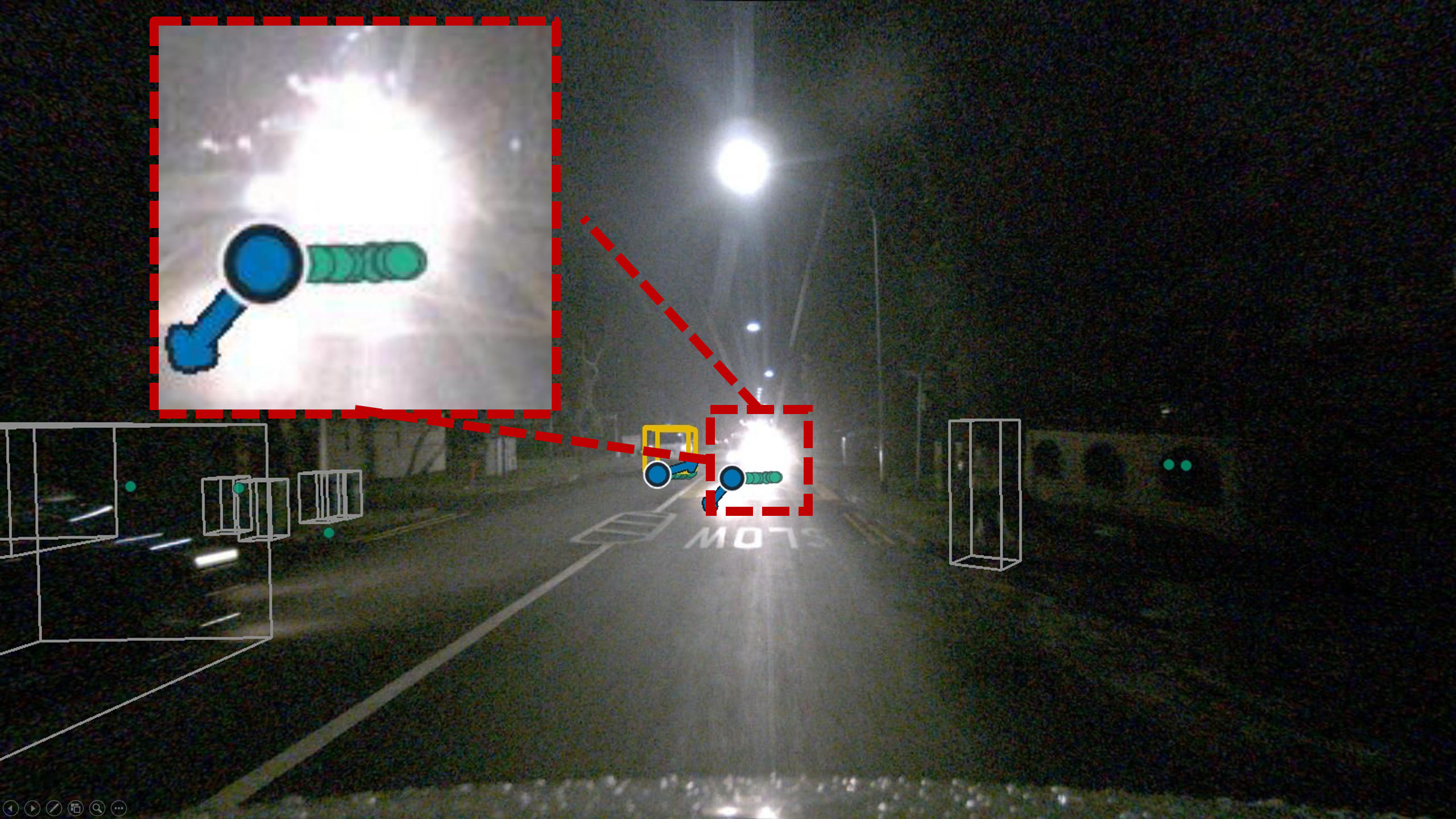}}
\hfill
\subfloat[Unannotated oncoming vehicle in~rain.]{
    \includegraphics[width=0.24\linewidth]{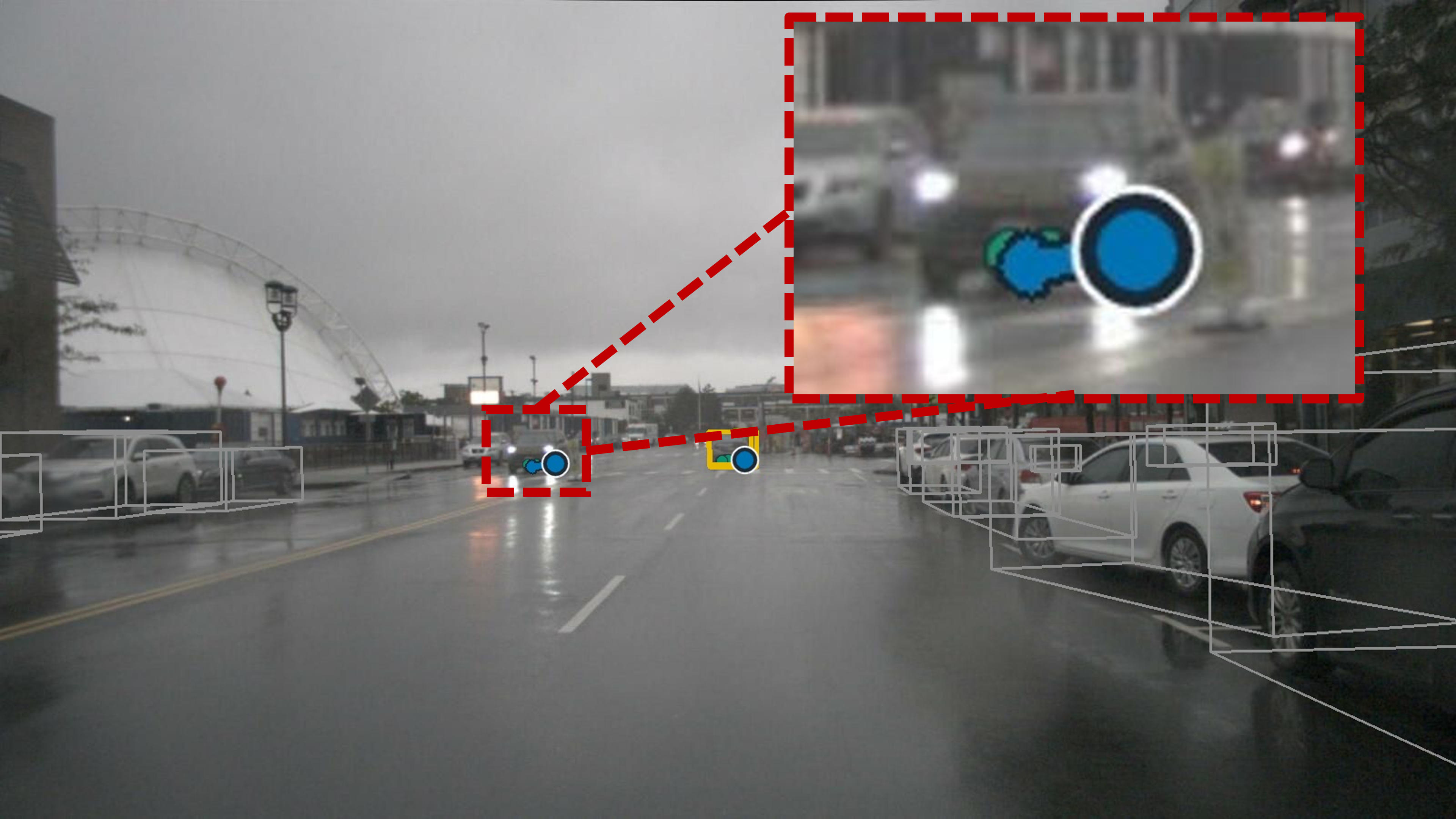}}
\hfill
\subfloat[Unannotated motorcycle under headlight~glare.]{
    \includegraphics[width=0.24\linewidth]{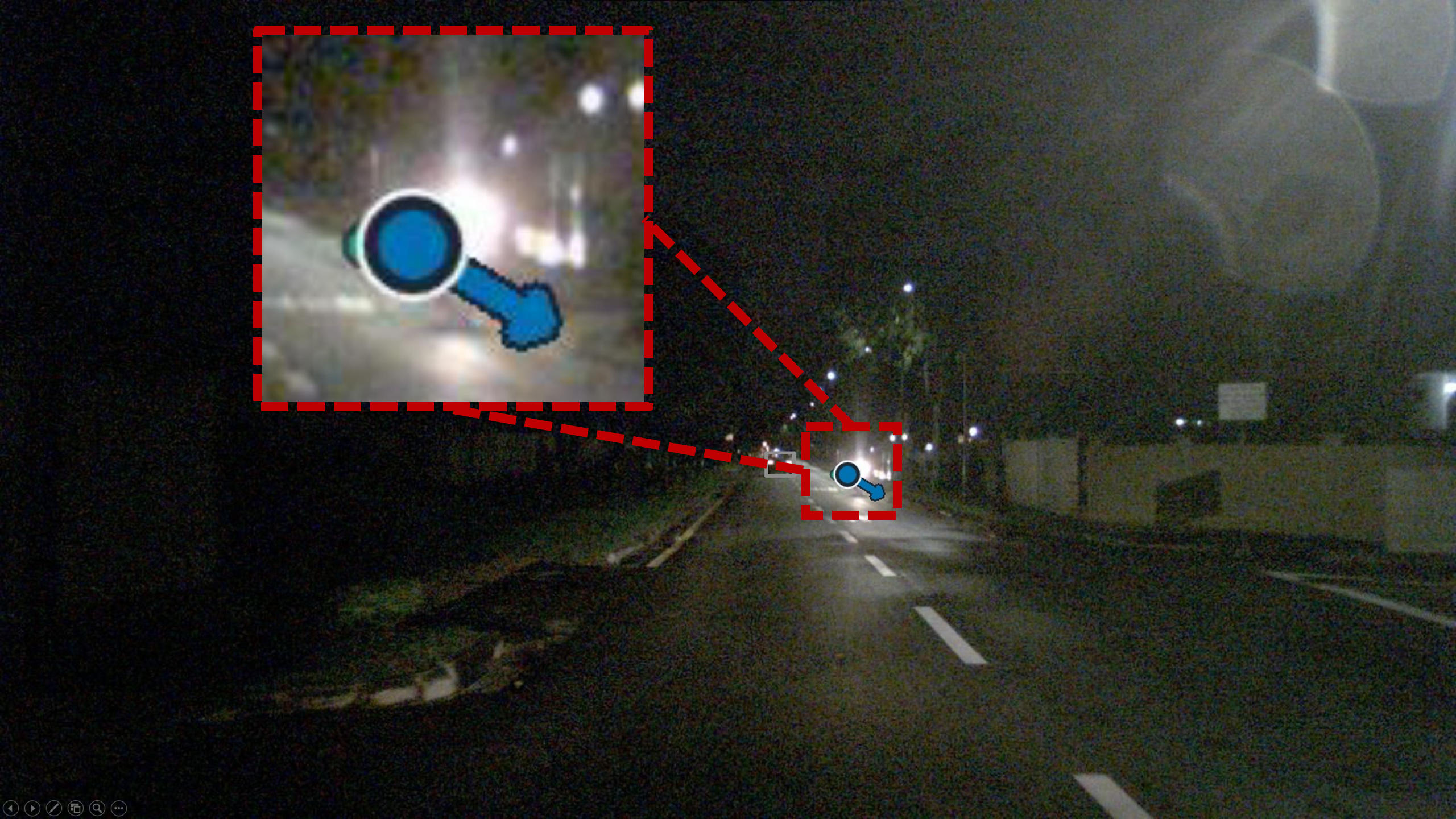}}

\caption{Qualitative results of PART++ on nuScenes.
(a)--(d) Rare and safety-relevant objects.
(e)--(h) Occlusion, low light, rain, and headlight glare.
(i)--(l) Moving objects missing from the nuScenes annotations.
\textcolor[HTML]{00C853}{Bright-green boxes} mark moving objects in
categories excluded from the standard nuScenes evaluation.
\textcolor[HTML]{E6B800}{Yellow boxes} mark moving objects included in
our evaluation, and \textcolor[HTML]{8C8C8C}{gray boxes} mark other
annotated objects. \textcolor[HTML]{009E73}{Teal markers} show moving
radar returns. \textcolor[HTML]{0072B2}{Blue markers and arrows} show
the surface points and ground-plane velocities predicted by PART++,
respectively.}
\label{fig:qualitative}
\end{figure*}

\section{Introduction}\label{sec:introduction}

\IEEEPARstart{R}{eliable} environment perception remains essential for robotics and autonomous
driving. Even in emerging end-to-end and vision-language-action systems, object detection, semantic segmentation, and occupancy prediction
provide interpretable intermediate representations of the surrounding
scene~\cite{mao20233d,Chen10614862End2End}. Most existing detectors learn
visual appearance or lidar geometry from closed-set annotations. Their
reliability therefore depends on how well the training data cover the
deployment environment. However, rare or unseen moving objects may be suppressed as
background, while adverse weather and unusual illumination can degrade sensor
observations~\cite{10377785Robo3D,10197287GLARE}. Additional data collection
and simulation can broaden this coverage, but rare events remain costly to
acquire and simulated measurements retain a gap from real sensors
~\cite{S2R-Bench}.

As a physical cue shared across object categories, motion complements
visual appearance and lidar geometry. For example, if an unfamiliar object crosses the
vehicle's path, its approximate location and a reliable velocity estimate can
inform braking even when its class and shape are uncertain. Radar measures
radial velocity directly through the Doppler effect. It can still provide
motion cues when glare or low light degrades camera images, or when rain
or partial occlusion obscures visual features and reduces the geometric
detail captured by lidar. A detector can reduce its reliance
on closed-set annotations by learning to recognize coherent motion
across radar returns.

In practice, training annotations cannot cover every type of moving
object a detector may encounter. An unmatched radar cluster may therefore
come from clutter or from a rare moving object outside the annotated
categories. Sparse surface returns,
limited angular resolution, and multipath also hinder
three-dimensional (3D) box recovery~\cite{Yang2020RadarNet}. Doppler
measurements from multiple points on the same object can jointly resolve
its ground-plane velocity if their lines of sight differ
sufficiently~\cite{Kellner2014DualDoppler}. When these directions are
nearly parallel, small Doppler errors can lead to large errors in the
tangential component.
These challenges motivate class-agnostic moving-object detection from radar.

\begin{samepage}
\emph{How can we use radar's physical measurements and temporal cues to
infer the presence, surface location, and ground-plane velocity of moving
objects, even when their categories are absent from the training
annotations?}\par
\end{samepage}

We address this question with PART++. Its design has four main components.

\begin{itemize}
    \setlength{\itemsep}{1pt}
    \setlength{\parskip}{0pt}
    \setlength{\parsep}{0pt}

    \item \textbf{Lightweight Radar-Only Detection.} PART++ is a fully sparse
    Transformer with about 1.2 million parameters. It processes radar points
    and object queries directly for class-agnostic moving-object detection,
    avoiding dense bird's-eye-view (BEV) features. It supports both conventional
    3D radar (range, azimuth, and Doppler) and four-dimensional (4D) radar
    with elevation measurements.

    \item \textbf{Physics-Aware Query Initialization and Cross-Attention.}
    Doppler-Aware Query Initialization (DAQI) forms object queries from
    radar clusters coherent in position and
    velocity. Physics-Guided Cross-Attention (PGCA) uses Doppler consistency
    and radar cross section (RCS) to associate individual radar returns with each
    object query. The decoder uses the weighted returns to refine the
    velocity estimate and locate a surface point.

    \item \textbf{Spatiotemporal Motion Refinement (STMR).} Cluster centroid
    motion across sweeps refines the tangential velocity, and causal attention
    over past frames refines the current queries. On both datasets, combining
    these components yields lower velocity error than using either alone.

    \item \textbf{Uncertainty-Aware Supervision (UAS).} We randomly mask
    ground-truth (GT) boxes and assign graded existence targets to plausible
    radar-supported queries. This reduces reliance on exhaustive annotations
    of long-tail moving objects.
\end{itemize}

In earlier work, we introduced the Physics-Aware Radar Transformer
(PART)~\cite{Sun2026PART}, a sparse detector that combines DAQI, PGCA,
and UAS. Its nuScenes evaluation included adverse-weather and rare-object
experiments. PART++ adds STMR and adapts point features and Doppler projection
to 4D radar. We evaluate this adaptation on
View-of-Delft (VoD)~\cite{Palffy2022ViewOfDelft}
under the same class-agnostic protocol as on nuScenes. We add occlusion
analyses that compare recall and errors by annotated camera visibility on
nuScenes and by occlusion level on VoD.

PART and PART++ achieve class-agnostic average precision (CA-AP)
scores of $0.8881$ and $0.8896$, respectively, for moving objects in the
standard nuScenes validation pool~\cite{Caesar2019nuScenes}. With STMR,
PART++ reduces mean average velocity error (mAVE) from $0.7396$ to
$0.6972$~m/s on nuScenes and from $0.9117$ to $0.6342$~m/s on VoD.
Fig.~\ref{fig:qualitative} shows representative detections in challenging
conditions, including moving objects absent from the nuScenes annotations
but detected by PART++.


\section{Related Work}\label{sec:related_work}

\subsection{Radar-Based 3D Object Detection}\label{subsec:radar_based_3d_object_detection}

Most 3D object detectors use lidar~\cite{Shi2022PVRCNN++,Yin2021CenterPoint,chen2023voxenext}, cameras~\cite{wang2021fcos3d,wang2021pgd,liu2022petr}, or their fusion~\cite{Liu2023BEVFusion}, owing to their accurate geometry, rich appearance, or both. Radar is usually an auxiliary modality that supplies range and Doppler cues~\cite{Song2024LiRaFusion,Kim2024CRTFusion}. Detection therefore remains dependent on lidar or camera when adverse weather or poor illumination degrades the primary input.

Radar-only 3D detection has received less attention because radar returns are sparse, noisy, and susceptible to multipath reflections. Existing methods adapt lidar-oriented designs using graph neural networks~\cite{Svenningsson2021RadarPointGNN} or hybrid grid--point backbones~\cite{Ulrich2022KPConvPillars}. AttentiveGRU~\cite{Saini2025AttentiveGRU} instead aggregates temporally correlated radar features, while RadarDistill~\cite{Geonho2024RadarDistill} transfers lidar features to a radar-only student.

These methods largely retain closed-set 3D box formulations inherited from lidar or depend on lidar supervision, leaving radar's Doppler geometry and RCS
evidence underused for target association. More fundamentally, a finite training taxonomy is unlikely to capture the full
diversity of moving objects encountered in real-world driving. Long-tail and previously unseen targets can produce coherent radar clusters.
Conventional closed-set supervision does not explicitly account for this
ambiguity, limiting generalization beyond the annotated categories.

\subsection{Transformer-Based 3D Detectors}\label{subsec:transformer_based_3d_detectors}

The Detection Transformer (DETR) formulates detection as set prediction
with learned queries and bipartite matching, eliminating non-maximum
suppression~\cite{Carion2020DETR}.
DETR3D extends this framework to multi-view 3D detection by projecting
query reference points into the camera views~\cite{Wang2021DETR3D}.
Both methods initialize queries independently of the input scene.

For point clouds, Voxel Transformer and the Single-stride Sparse
Transformer (SST) apply attention to voxel
features~\cite{Mao2021VoxelTransformer,Fan2022SST}. 3DETR processes point
features and uses farthest point sampling to place queries across the point
cloud~\cite{Misra20213DETR}. CenterFormer selects likely object centers from
a learned BEV heatmap and uses their features as
queries~\cite{Zhou2022CenterFormer}. CT3D uses local point features to
refine boxes from a region proposal network~\cite{Shenga2021CT3D}.

These point-cloud methods use spatial evidence to form or refine object
hypotheses. With sparse radar returns, a further challenge is to use
physical measurements to initialize queries and determine which returns
support each moving-object hypothesis.

\subsection{Radar Motion Estimation}
\label{subsec:radar_motion_estimation}

Doppler measurements and changes in return positions across scans provide
complementary evidence for estimating motion from radar.

Kellner et al. estimate planar rigid-body motion using simultaneous
observations from two Doppler radars~\cite{Kellner2014DualDoppler}.
RadarMOSEVE incorporates radial velocity into attention for moving-point
segmentation and ego-velocity estimation~\cite{Pang2024RadarMOSEVE}. CMFlow is trained with cross-modal supervision to estimate point-wise
displacement between consecutive 4D radar scans~\cite{Ding2023CMFlow}.
Radar Instance Transformer enriches the current scan with historical
observations to segment moving instances~\cite{Zeller2024RadarInstanceTransformer}.
Radar Tracker combines temporal offsets and instance features to associate
moving instances across scans~\cite{Zeller2024RadarTracker}.

Even with multiple radar returns, estimating an object's ground-plane
velocity from radial Doppler measurements can be difficult. When the
returns share nearly the same line of sight (LOS), the measurements
weakly constrain the tangential component.

In this paper, we propose PART++, a
class-agnostic detector that uses physical radar measurements and temporal
evidence to address these challenges.


\section{PART++}\label{sec:part}

\begin{figure*}[!t]
\centering
\includegraphics[width=0.7\textwidth]{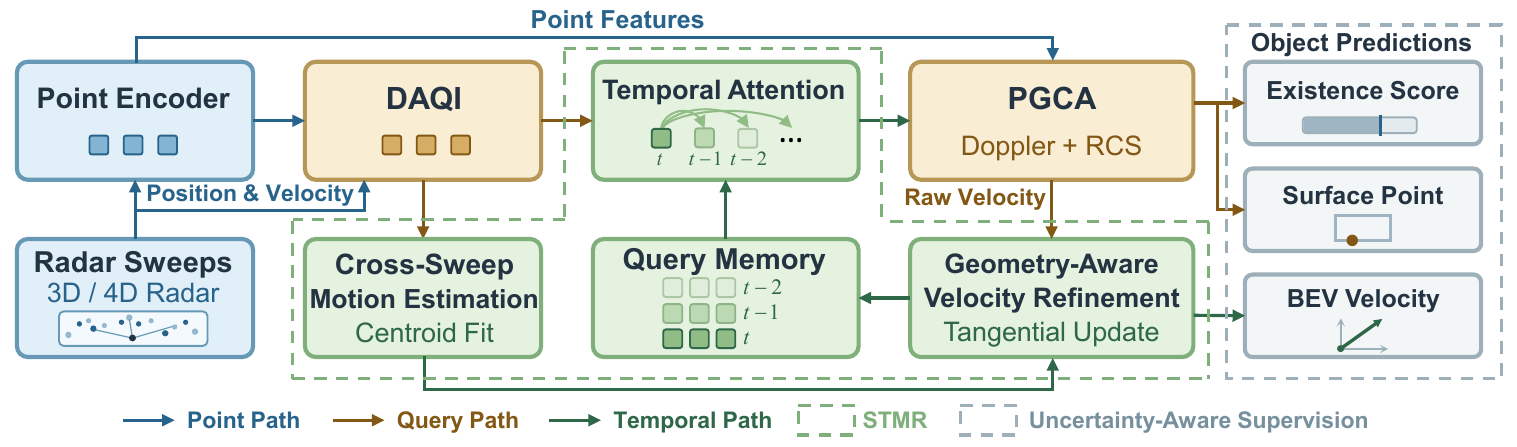}
\caption{Overview of PART++.}
\label{fig:overview}
\end{figure*}

Fig.~\ref{fig:overview} shows PART++, a fully sparse radar-only Transformer
with about 1.2 million parameters. Its encoder processes radar returns
directly as point tokens. DAQI initializes object queries from clusters
formed in position and velocity space. In the decoder, PGCA weights the
contribution of each radar return to each object query. STMR adds
historical query context and uses displacement across sweeps to refine
tangential velocity.
The prediction heads estimate class-agnostic existence confidence, a surface
point, and ground-plane velocity, with an auxiliary center estimate. Base
training combines point-wise surface supervision with UAS.
Sequence fine-tuning then learns motion refinement while keeping
the point encoder fixed.

\subsection{Point Embedding and Encoder}\label{subsec:point_embedding_and_encoder}

On nuScenes, we aggregate up to six sweeps from each of the five radar
sensors. We extrapolate positions to the reference time using ego-compensated
velocities and express the returns in the current \texttt{RADAR\_FRONT} frame.
We retain returns within the $[-54,54]^2$~m horizontal window whose
ego-compensated planar speed is at least $0.5$~m/s. For VoD, we transform
the supplied five-scan radar accumulation to the current lidar frame.
We align each scan with its corresponding points in the accumulation
to recover the source radar's origin and LOS for each return. We retain
returns within the camera field of view and restrict their horizontal
coordinates $(x,y)$ and height $z$ to
$x\in[0,51.2]$~m, $y\in[-25.6,25.6]$~m, and $z\in[-3,2]$~m.
We apply the same $0.5$~m/s cutoff to the magnitude of compensated Doppler.

Both representations include position, RCS, time relative to the reference
frame, source LOS, and local density. The 16-channel nuScenes representation
uses two-dimensional (2D) position and LOS vectors. Its motion features
are the two components of ego-compensated planar velocity and the
magnitude of that velocity. It also
includes six uncertainty descriptors derived from the root-mean-square
values reported by the sensor for position and velocity.
The 13-channel VoD representation uses 3D position and LOS vectors.
We normalize the signed, ego-compensated Doppler velocity and multiply
it by the unit LOS vector. The motion features include both the normalized
scalar and the three Cartesian components of the resulting radial velocity
vector. We estimate local density from the five nearest neighbors in
the ground plane on nuScenes and in 3D on VoD.

For either input format, a three-layer multilayer perceptron (MLP) maps
each retained return to a 128-dimensional point token. After spatial and
motion filtering, validation frames contain a median of 46 tokens on
nuScenes and 92 on VoD. The token count is below 300 in $99.7\%$ and
$99.2\%$ of these frames, respectively. These short sequences make global
self-attention practical despite its quadratic cost.

Each of the three encoder blocks applies a point-wise variant of
squeeze-and-excitation channel attention (SECA)~\cite{Hu2018SENet},
multi-head self-attention, and a feed-forward
network (FFN). SECA computes channel weights independently for each point
and is followed by layer normalization. Self-attention and the FFN each
use a residual connection followed by layer normalization. For both radar
formats, self-attention applies 2D rotary position embeddings
(RoPE)~\cite{Heo2024RoPEViT} to queries and keys using normalized $x$ and $y$
coordinates. The final block predicts point-wise surface offsets and adds
their embeddings to the point features passed to decoder cross-attention.

\subsection{Doppler-Aware Query Initialization (DAQI)}\label{subsec:daqi}

Scene-independent learned queries offer limited spatial guidance in sparse
radar scenes. DAQI applies density-based spatial clustering of applications
with noise (DBSCAN)~\cite{Ester1996DBSCAN} to the retained returns in the
joint space $[x,y,v_x,v_y]$. The horizontal coordinates $x$ and $y$ are
in meters, and the velocity components $v_x$ and $v_y$ are in meters per
second. We set the neighborhood radius to $\epsilon=2.0$
and require at least three points in a core point's neighborhood, including
the point itself. On nuScenes, we use each return's ego-compensated
planar velocity. On VoD, we convert the horizontal components of the
radial velocity vector back to meters per second for clustering.

Let $i$ index retained radar returns and $k$ index object queries in a
frame. Each return has a BEV position $\bm{p}_i\in\mathbb R^2$ and an
encoder feature $\bm{f}_i$. For query $k$, let $\mathcal C_k$ contain the
indices of the returns in its cluster. We initialize the query position
$\bm{p}_k$ and feature $\bm{q}_k^{\mathrm{init}}$ as
\begin{equation}
\bm{p}_k=
\frac{1}{\lvert\mathcal C_k\rvert}\sum_{i\in\mathcal C_k}\bm{p}_i,
\qquad
\bm{q}_k^{\mathrm{init}}=
\frac{1}{\lvert\mathcal C_k\rvert}\sum_{i\in\mathcal C_k}\bm{f}_i.
\label{eq:daqi}
\end{equation}
Here $\lvert\mathcal C_k\rvert$ is the cluster size. The decoder takes
the return position $\tilde{\bm{p}}_i$ and the query position
$\tilde{\bm{p}}_k$ as inputs, where the tilde denotes normalization.

We cap the number of queries at $K=100$ per frame. During early base training,
when $K_{\mathrm{d}}>0$ cluster queries are retained, we add
$\min\{K_{\mathrm{d}},K-K_{\mathrm{d}}\}$ random negatives.
Rejection sampling favors positions away from cluster queries
and GT matching regions. During streaming fine-tuning and
inference, we use cluster-derived queries.

\begin{figure}[!t]
\centering
\includegraphics[width=\columnwidth]{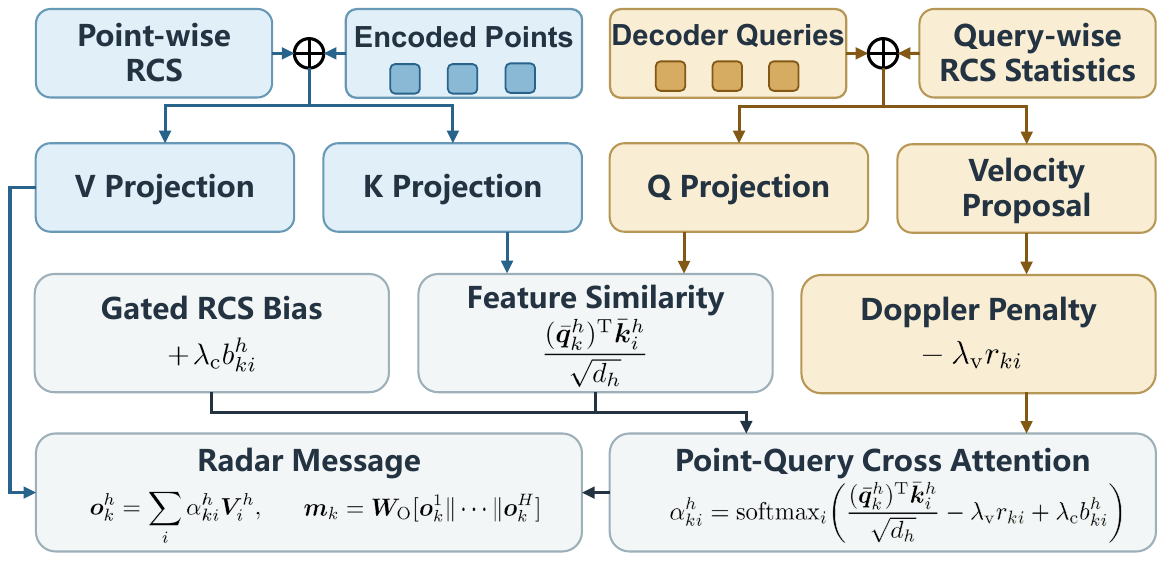}
\caption{PGCA architecture. RCS conditions the query, key, and value
projections and adds a gated bias to the attention logits. The Doppler
penalty compares the projected velocity proposal with the normalized
signed radial velocity $\tilde d_i$ of return $i$. Cross-attention
aggregates the weighted values into a radar message for each query.}
\label{fig:pgca_architecture}
\end{figure}

\subsection{Physics-Guided Cross-Attention (PGCA)}\label{subsec:pgca}

To determine
how much each return contributes to an object query, PGCA combines learned feature similarity, Doppler consistency, and RCS
to weight radar returns for each object query
(Fig.~\ref{fig:pgca_architecture}). In each decoder layer, PGCA updates
the query feature $\bm{q}_k$ after self-attention and before the FFN.
In the final layer, $\bm{q}_k$ includes temporal context when available.

\begin{figure}[!t]
\centering
\includegraphics[width=0.7\linewidth]{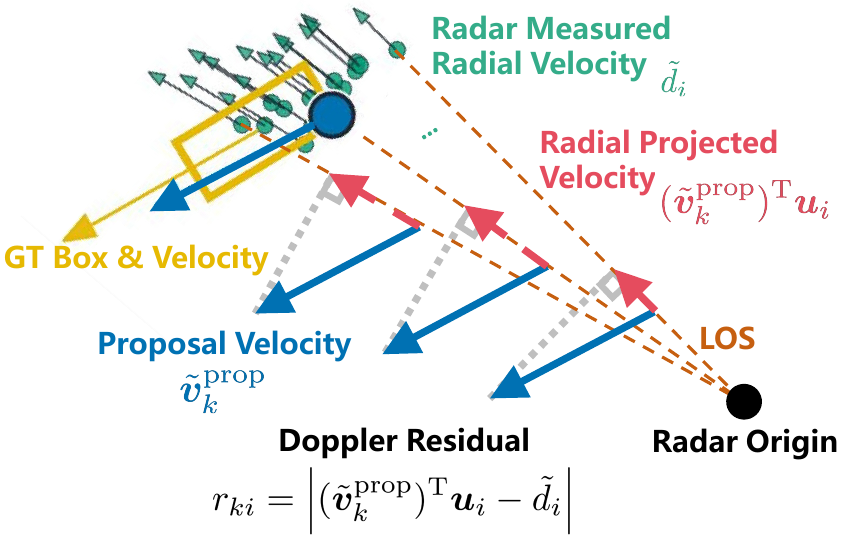}
\caption{Doppler residual in BEV. PGCA projects the
\textcolor[HTML]{0071B3}{query velocity proposal} onto each return's
\textcolor[HTML]{C65F10}{source-radar LOS}. The residual $r_{ki}$ is the
absolute difference between the \textcolor[HTML]{E54C5E}{projected radial velocity}
and the \textcolor[HTML]{34AC89}{radar-measured radial velocity~$\tilde d_i$},
both normalized. The \textcolor[HTML]{E6B902}{GT velocity} is shown for reference.}
\label{fig:doppler_projection}
\end{figure}

Returns from the same object can have different radial velocities because
their LOS directions differ. We therefore test whether the proposed object
motion is consistent with each return along its own LOS. A two-layer MLP
$g_{\mathrm{prop}}$ maps $\bm{q}_k$ to a normalized ground-plane velocity
proposal $\tilde{\bm{v}}_k^{\mathrm{prop}}$. Let $\bm{u}_i$ contain the
horizontal components of the unit source-radar LOS in the reference frame.
On VoD, we normalize the LOS in 3D before taking these components.
We compute the Doppler residual $r_{ki}$ from the projected proposal
and the normalized signed radial velocity $\tilde d_i$ as
\begin{equation}
\tilde{\bm{v}}_k^{\mathrm{prop}}=g_{\mathrm{prop}}(\bm{q}_k),
\qquad
r_{ki}=\left\lvert
(\tilde{\bm{v}}_k^{\mathrm{prop}})^{\mathrm{T}}\bm{u}_i-\tilde d_i
\right\rvert.
\label{eq:doppler_residual}
\end{equation}
The superscript $\mathrm{T}$ denotes transposition. We derive $\tilde d_i$
from the LOS projection of ego-compensated point velocity on nuScenes and from
compensated Doppler on VoD. Fig.~\ref{fig:doppler_projection} illustrates
the residual geometry in BEV.

Returns with similar Doppler residuals can still differ in scattering
strength. PGCA therefore compares each return's normalized RCS $c_i$ with
the RCS statistics of the query's DAQI cluster. The entries of
$\bm{\rho}_k=[\mu_k,\sigma_k,c_k^{\min},c_k^{\max}]^{\mathrm{T}}$ are the
cluster mean, standard deviation, minimum, and maximum, respectively.
The query projection uses the cluster statistics, and the key and value
projections use the point RCS. With $\Vert$ denoting feature concatenation,
the projected vectors are
\begin{equation}
\begin{aligned}[b]
\bm{Q}_k&=\bm{W}_{\mathrm{Q}}[\bm{q}_k\Vert\bm{\rho}_k],\\
\bm{K}_i&=\bm{W}_{\mathrm{K}}[\bm{f}_i\Vert c_i],\\
\bm{V}_i&=\bm{W}_{\mathrm{V}}[\bm{f}_i\Vert c_i].
\end{aligned}
\label{eq:rcs_injection}
\end{equation}
Here $\bm{W}_{\mathrm{Q}}$, $\bm{W}_{\mathrm{K}}$, and
$\bm{W}_{\mathrm{V}}$ are learned projection matrices. We omit the
projection biases for brevity.

RCS also contributes directly to the attention logits. Let
$h=1,\ldots,H$ index the $H$ attention heads. An MLP maps
$[c_i\Vert\bm{\rho}_k]$ to one response $\psi_{ki}^h$ per head.
A second MLP uses the per-head means and maxima
over valid pairs in each sample to produce sigmoid gates $\gamma_h$.
The bias $b_{ki}^h=\gamma_h\psi_{ki}^h$ thus adapts to each sample and head.

To encode relative position, we apply 2D RoPE to $\bm{Q}_k$ and $\bm{K}_i$
at $\tilde{\bm{p}}_k$ and $\tilde{\bm{p}}_i$, respectively, before splitting
the vectors across heads. Let $\bar{\bm{q}}_k^h$ and $\bar{\bm{k}}_i^h$
denote the resulting query and key in head $h$ of dimension $d_h$.
We penalize the Doppler residual and add the RCS bias to obtain the
attention weight
\begin{equation}
\alpha_{ki}^h=\operatorname{softmax}_i\!\left(
\frac{(\bar{\bm{q}}_k^h)^{\mathrm{T}}\bar{\bm{k}}_i^h}{\sqrt{d_h}}
-\lambda_{\mathrm{v}} r_{ki}+\lambda_{\mathrm{c}} b_{ki}^h
\right).
\label{eq:pgca_attention}
\end{equation}
The softmax runs over valid returns $i$. The learnable weights
$\lambda_{\mathrm{v}}$ and $\lambda_{\mathrm{c}}$ control the Doppler and
RCS terms, respectively. Both start at one and are shared across heads
within each layer.

Let $\bm{V}_i^h$ be the part of $\bm{V}_i$ assigned to head $h$ and
$\bm{W}_{\mathrm{O}}$ the learned output projection matrix. The weighted
sum $\bm{o}_k^h$ for each head and the combined radar message $\bm{m}_k$
are given by
\begin{equation}
\bm{o}_k^h=\sum_i\alpha_{ki}^h\bm{V}_i^h,
\qquad
\bm{m}_k=\bm{W}_{\mathrm{O}}[\bm{o}_k^1\Vert\cdots\Vert\bm{o}_k^H].
\label{eq:pgca_message}
\end{equation}
Both PGCA and the FFN update the query through a residual connection
followed by layer normalization. In the final layer, the velocity head uses $\bm{m}_k$
directly to correct the velocity proposal. The surface head uses the
updated query to predict an offset from the DAQI centroid.

\subsection{Spatiotemporal Motion Refinement (STMR)}\label{subsec:stmr}

STMR uses radar evidence at two time scales (Fig.~\ref{fig:overview}).
Displacement across sweeps refines the current velocity estimate. The
refined velocities help align past queries so the decoder can use earlier
observations when the current frame has few returns.

\begin{figure}[!t]
\centering
\includegraphics[width=\columnwidth]{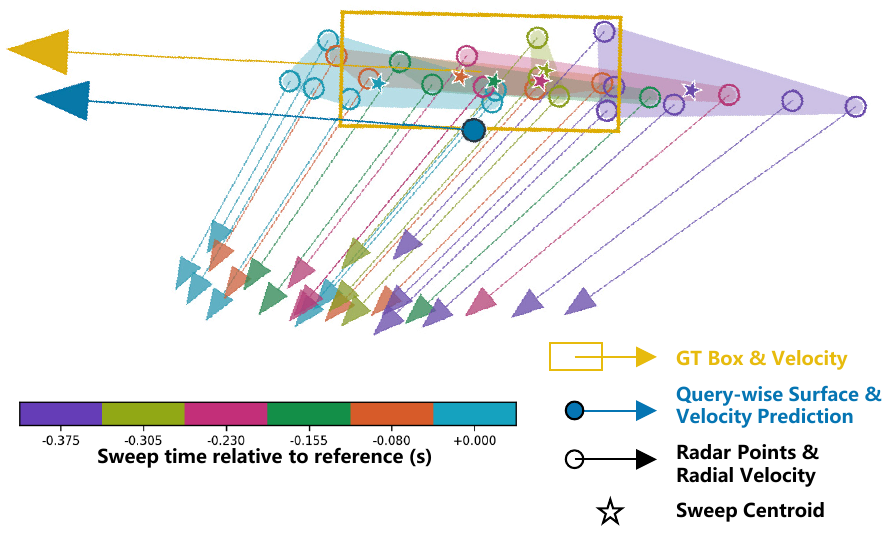}
\caption{Geometry-aware velocity refinement in STMR. Point colors encode
relative sweep times. STMR uses the displacement of sweep centroids (stars)
to refine tangential velocity with a learned scale. We show the
\textcolor[HTML]{0575B3}{predicted surface point and velocity} alongside
the \textcolor[HTML]{E7BB0D}{GT box and velocity}.}
\label{fig:cross_sweep_motion}
\end{figure}

\noindent\textbf{Cross-Sweep Motion Estimation.}
When returns have similar LOS directions, their displacement across sweeps
provides a complementary cue for tangential motion. Let
$\bm{p}_i^{\mathrm{meas}}$ denote the BEV position of return $i$ at
measurement time, expressed in the current reference frame. For the fit,
we use positions before extrapolation on nuScenes and the aligned
positions from VoD's five-scan accumulation.

We group the returns in each DAQI cluster by timestamp. Let $\mathcal S_k$
index the nonempty groups of cluster $k$ and $\mathcal C_{ks}$ contain
the return indices in group $s\in\mathcal S_k$. We compute each centroid as
$\bm{c}_{ks}=\lvert\mathcal C_{ks}\rvert^{-1}
\sum_{i\in\mathcal C_{ks}}\bm{p}_i^{\mathrm{meas}}$
(Fig.~\ref{fig:cross_sweep_motion}). Let $t_s$ denote the timestamp of
group $s$ relative to the reference time. The slope of the ordinary
least squares (OLS) fit to these centroids gives the ground-plane velocity
\begin{equation}
\bm{v}_k^{\mathrm{geo}}=
\frac{\sum_{s\in\mathcal S_k}(t_s-\bar t_k)
(\bm{c}_{ks}-\bar{\bm{c}}_k)}
{\sum_{s\in\mathcal S_k}(t_s-\bar t_k)^2}.
\label{eq:scan-geometric-velocity}
\end{equation}
Here $\bar{\bm{c}}_k$ and $\bar t_k$ are the arithmetic means of
$\bm{c}_{ks}$ and $t_s$, respectively, over $s\in\mathcal S_k$.
We use the recorded sweep timestamps on nuScenes and a nominal scan
interval of $0.1$~s on VoD. The fit requires at least three distinct
timestamps spanning at least $0.2$~s.

\noindent\textbf{Geometry-Aware Velocity Refinement.}
The velocity head adds a correction predicted from the final PGCA
message to the velocity proposal. We convert the resulting normalized velocity
$\tilde{\bm{v}}_k^{\mathrm{raw}}$ to metric units to obtain
$\bm{v}_k^{\mathrm{raw}}$. However, tangential errors can persist when
Doppler provides little evidence of transverse motion. We
refine the raw velocity by adding a correction along the tangent, derived
from the difference between the fitted and raw velocities. Changes in the
observed reflections can shift cluster centroids, so we learn a correction
scale $\alpha_{\mathrm{g}}$ shared across queries. Let
$\bm{u}_k=[u_{k,x},u_{k,y}]^{\mathrm{T}}$ be the planar unit vector from
the reference radar origin to $\bm{p}_k$. Its unit tangent is
$\bm{n}_k=[-u_{k,y},u_{k,x}]^{\mathrm{T}}$. We retain the raw velocity
if the fit is unavailable or if the centroid coincides with the radar
origin, where the tangent is undefined. For all other queries, the
refined velocity is
\begin{equation}
\hat{\bm{v}}_k=\bm{v}_k^{\mathrm{raw}}+
\alpha_{\mathrm{g}}
\big[(\bm{v}_k^{\mathrm{geo}}-\bm{v}_k^{\mathrm{raw}})^{\mathrm{T}}\bm{n}_k\big]
\bm{n}_k.
\label{eq:tangential-velocity-calibration}
\end{equation}
We parameterize the scale as $\alpha_{\mathrm{g}}=1+\delta_{\mathrm{g}}$
and initialize the unconstrained learnable offset $\delta_{\mathrm{g}}$
to zero. The final velocity loss trains the offset and the unfrozen
decoder weights with the scan fit detached.

\noindent\textbf{Query Memory.}
Let $j$ index historical queries, with $\tau$ denoting the source time of
query $j$. We cache queries derived from DAQI clusters, regardless of
GT annotations or existence scores. Each entry stores the query feature
$\bm{q}_{j,\tau}$ before temporal attention, the DAQI
position $\bm{p}_{j,\tau}$, and the refined velocity
$\hat{\bm{v}}_{j,\tau}$. During fine-tuning, we treat cached states as
fixed inputs when backpropagating the current-frame loss. We read records
from up to four past frames within a history window of $T=3$~s. We reset
the memory at scene and split boundaries.

\noindent\textbf{Temporal Attention.}
For each past query $j$, the rotation matrix $\bm{R}$ and translation
vector $\bm{t}$ map its source frame at $\tau$ to the current frame at
$t$ in BEV. Given the elapsed time $\Delta t=t-\tau$, we compute an
ego-aligned position ($\mathrm{ego}$) and a position extrapolated at
constant velocity ($\mathrm{cv}$) as
\begin{equation}
\begin{aligned}[b]
\bm{p}_{j,t}^{\mathrm{ego}}&=\bm{R}\bm{p}_{j,\tau}+\bm{t},\\
\bm{p}_{j,t}^{\mathrm{cv}}&=\bm{p}_{j,t}^{\mathrm{ego}}+
\Delta t\,\bm{R}\hat{\bm{v}}_{j,\tau}.
\end{aligned}
\label{eq:temporal-position-hypotheses}
\end{equation}
Queries from different objects can have similar features. We add a spatial
bias so attention can downweight matches with large ground-plane distances.
For each position hypothesis $c\in\{\mathrm{ego},\mathrm{cv}\}$, the
spatial score for current query $k$ and past query $j$ is
\begin{equation}
a_{kj}^c=-\frac{\lVert\bm{p}_k-\bm{p}_{j,t}^c\rVert_2^2}
{2(\sigma+\kappa\Delta t)^2}.
\label{eq:temporal-spatial-hypotheses}
\end{equation}
Here $\lVert\cdot\rVert_2$ denotes the Euclidean norm. The spatial scale
starts at $\sigma=4$~m and grows at $\kappa=1$~m/s to account for greater
positional uncertainty at longer time lags.

Velocity errors or changes in speed or direction can make extrapolation
unreliable. For each past query $j$, we therefore learn a weight $\beta_j$
for extrapolation and assign $1-\beta_j$ to ego alignment. An MLP with
a sigmoid output predicts $\beta_j$ from the cached feature, normalized
age $\Delta t/T$, and normalized displacement. Both hypotheses share
one value and contribute to the spatial bias
\begin{equation}
b_{kj}=\log\!\left[
(1-\beta_j)\exp(a_{kj}^{\mathrm{ego}})
+\beta_j\exp(a_{kj}^{\mathrm{cv}})\right].
\label{eq:temporal-motion-bias}
\end{equation}
We initialize $\beta_j$ at $0.1$ to favor ego alignment early in training.

Let $\bm{q}_{k,t}$ be the current feature after self-attention in the
last decoder layer. In temporal attention, head $h$ projects
$\bm{q}_{k,t}$ and $\bm{q}_{j,\tau}$ with position and age embeddings
to form the query $\bm{Q}_{k,t}^h$ and key $\bm{K}_{j,t}^h$, respectively.
The value $\bm{V}_{j,t}^h$ is
a projection of the cached feature. All heads share the spatial
bias $b_{kj}$. For each current cluster-derived query with available
history, the attention weight $w_{kj}^h$ and head output $\bm{z}_k^h$ are
\begin{equation}
\begin{aligned}[b]
w_{kj}^h &= \operatorname{softmax}_j\!\left(
\frac{(\bm{Q}_{k,t}^h)^{\mathrm{T}}\bm{K}_{j,t}^h}{\sqrt{d_h}}+b_{kj}
\right),\\
\bm{z}_k^h &= \sum_j w_{kj}^h\bm{V}_{j,t}^h.
\end{aligned}
\label{eq:temporal-cross-attention}
\end{equation}
The softmax and sum run over valid past queries $j$. We use the output
projection $g_{\mathrm{O}}$ to combine the heads and update the query
feature before PGCA as
\begin{equation}
\bm{q}_k=\bm{q}_{k,t}+
g_{\mathrm{O}}([\bm{z}_k^1\Vert\cdots\Vert\bm{z}_k^H]).
\label{eq:temporal-query-update}
\end{equation}
The output projection is initialized to zero. Queries without history
retain $\bm{q}_{k,t}$. After decoding, velocity refinement supplies the
velocity stored for subsequent frames.

\subsection{Prediction Heads and Loss}\label{subsec:prediction-heads-and-loss}

\noindent\textbf{Query-Wise Prediction.}
In the third and final decoder layer, PGCA and the FFN update the query
feature $\bm{q}_k$ to $\bm{q}'_k$. From $\bm{q}'_k$, the existence head
$g_{\mathrm{exist}}$ predicts a logit $z_k$ and applies a sigmoid to
obtain the class-agnostic existence score $\hat e_k$.
Both localization heads take $\bm{q}'_k$ and the normalized DAQI centroid
$\tilde{\bm{p}}_k$ as inputs and predict offsets in normalized BEV
coordinates. The query-wise surface head $g_{\mathrm{q\text{-}surf}}$
locates a radar-supported surface point $\hat{\bm{s}}_k$. The auxiliary
head $g_{\mathrm{center}}$ estimates the object center $\hat{\bm{c}}_k$
for comparison with center-based detectors.
The velocity head $g_{\mathrm{corr}}$ uses the final PGCA message
$\bm{m}_k$ to correct the velocity proposal.
\begin{equation}
\begin{aligned}[b]
\hat e_k&=g_{\mathrm{exist}}(\bm{q}'_k),\\
\hat{\bm{s}}_k&=\tilde{\bm{p}}_k+
g_{\mathrm{q\text{-}surf}}([\bm{q}'_k\Vert\tilde{\bm{p}}_k]),\\
\hat{\bm{c}}_k&=\tilde{\bm{p}}_k+
g_{\mathrm{center}}([\bm{q}'_k\Vert\tilde{\bm{p}}_k]),\\
\tilde{\bm{v}}_k^{\mathrm{raw}}&=\tilde{\bm{v}}_k^{\mathrm{prop}}+
g_{\mathrm{corr}}(\bm{m}_k).
\end{aligned}
\label{eq:prediction-heads}
\end{equation}
We zero-initialize the final layers of both localization heads so that
early matching starts at the DAQI centroid. After converting the raw velocity to
metric units, PART++ applies~\eqref{eq:tangential-velocity-calibration}
to eligible queries.

\begin{figure}[!t]
\centering
\includegraphics[width=0.8\linewidth]{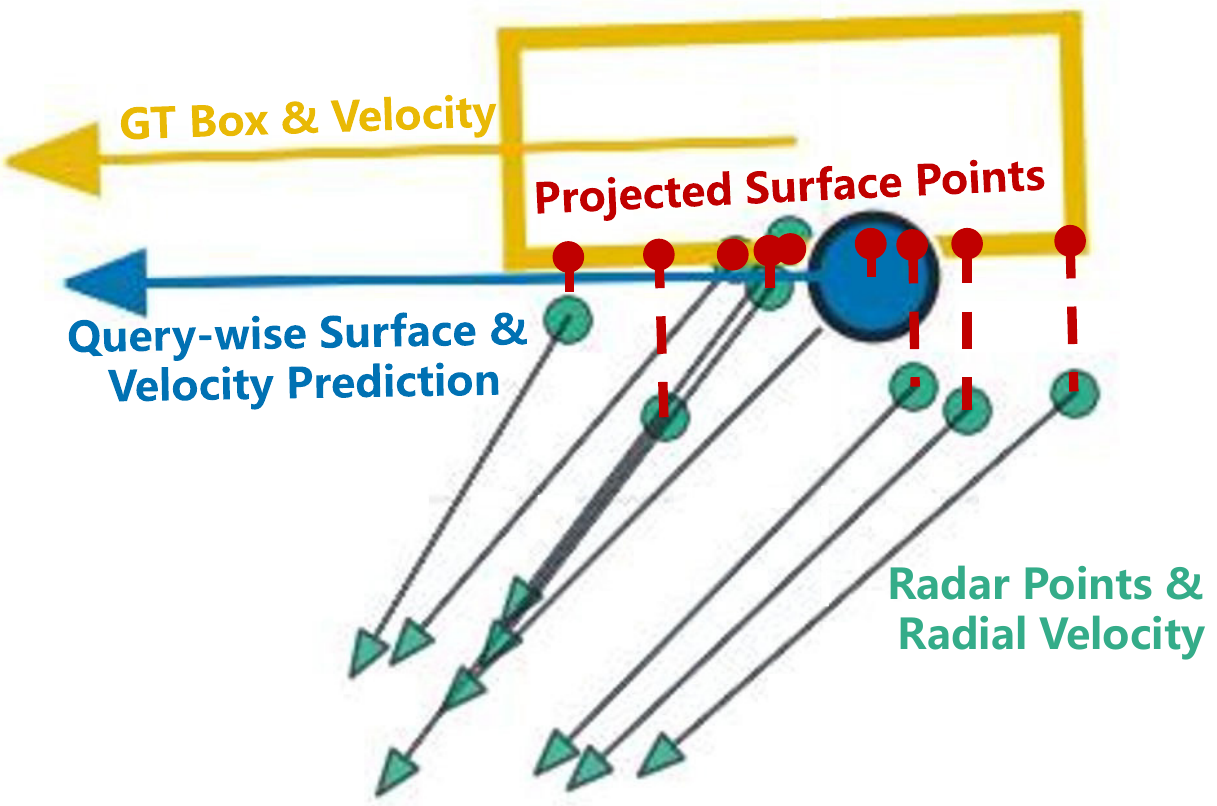}
\caption{Point-wise and query-wise surface supervision in BEV. We project
the \textcolor[HTML]{34AC89}{radar points} and the
\textcolor[HTML]{0071B3}{predicted surface point} onto the nearest locations
on the \textcolor[HTML]{E9B905}{GT box} perimeter. The
\textcolor[HTML]{C00000}{projected surface points} provide the point-wise
and query-wise regression targets, respectively.}
\label{fig:surface_point_projection}
\end{figure}

Radar returns can originate from different parts of an object's boundary.
During training, we therefore use the nearest surface point for both
query assignment and regression. Let $\Pi_b(\hat{\bm{s}}_k)$ denote the
point on the BEV perimeter of GT box $\mathcal B_b$ closest to
$\hat{\bm{s}}_k$ (Fig.~\ref{fig:surface_point_projection}). The
matching cost for query $k$ and box $b$ in normalized coordinates is
\begin{equation}
D_{kb}=\left\lVert\hat{\bm{s}}_k-\Pi_b(\hat{\bm{s}}_k)\right\rVert_2.
\label{eq:surface-cost}
\end{equation}
We allow more queries to match a large vehicle because its returns can
form several spatially separated clusters. On nuScenes,
for example, we allow up to three queries per truck or bus and one per
pedestrian or cyclist. We set the distance gate to one BEV box diagonal
for designated small-object classes, such as pedestrians and cyclists, and
half a diagonal for the remaining classes.
We use Hungarian matching to assign queries to GT boxes. For each pair
retained under the distance gates and per-box capacities, we regress the
surface point, center, and velocity with $\ell_1$ losses in normalized units.

\noindent\textbf{Point-Wise Surface Supervision.}
The Point-Wise Surface Head (PWSH) provides local geometric supervision
before the encoder features are pooled into queries. In the final encoder
block, PWSH maps each return's feature to a normalized BEV offset.
Adding this offset to the return position $\tilde{\bm{p}}_i$ yields the
point-wise surface prediction $\hat{\bm{s}}_i^{\mathrm{pt}}$.
For each associated return--box pair $(i,b)\in\mathcal A$, we project
the return itself onto the box perimeter to obtain the target
$\Pi_b(\tilde{\bm{p}}_i)$ (Fig.~\ref{fig:surface_point_projection}).
The point-wise surface loss
$\mathcal L_{\mathrm{p\text{-}surf}}$ averages the absolute errors over
all associated pairs and both BEV coordinates.
\begin{equation}
\mathcal L_{\mathrm{p\text{-}surf}}=
\frac{1}{\max\{2\lvert\mathcal A\rvert,1\}}\sum_{(i,b)\in\mathcal A}
\left\lVert\hat{\bm{s}}_i^{\mathrm{pt}}-\Pi_b(\tilde{\bm{p}}_i)\right\rVert_1.
\label{eq:point-surface-loss}
\end{equation}
The factor of two averages the $\ell_1$ error over $x$ and $y$.
During training and inference, we add embeddings of the predicted offsets
to the point features so the decoder can use the local surface estimates.

The total loss is a weighted sum of the existence, query-wise regression,
and auxiliary supervision losses.

\subsection{Uncertainty-Aware Supervision (UAS)}\label{subsec:uncertainty-aware-supervision}

An unmatched query may correspond to a moving object outside the annotated
categories. Assigning hard background labels to all unmatched queries can
suppress these detections, as illustrated in Fig.~\ref{fig:qualitative}.
UAS reduces reliance on exhaustive annotations by combining random GT
masking with soft existence targets. During early base training, we
independently mask each GT box
with probability $r_{\mathrm{mask}}=0.5$.
We resample the mask each time a training example is loaded. The same
annotated object can therefore provide hard supervision on one pass and
soft supervision on another. We retain masked boxes for association and
use soft targets to encourage the detector to infer existence from radar
evidence when hard labels are withheld.

Let $\mathcal Q_{\mathrm{p}}$ contain cluster-derived queries matched to
unmasked boxes within the distance gate, and $\mathcal Q_{\mathrm{m}}$ those
matched to masked boxes. The set $\mathcal Q_{\mathrm{u}}$ contains otherwise
unexplained queries with at least five radar returns. This minimum support
limits soft supervision from small clutter clusters. For these queries,
the midpoint target $0.5$ expresses uncertainty about object presence and
gives potential unannotated objects a training signal. A query matched to
a masked box receives a higher soft target of $0.75$ because the match
provides additional box-level evidence.
For each supervised query $k$, the existence target is
\begin{equation}
\raisebox{\dimexpr\depth-1.2\dp\strutbox\relax}{%
$\displaystyle y_k=\begin{cases}
1,&k\in\mathcal Q_{\mathrm{p}},\\
0.75,&k\in\mathcal Q_{\mathrm{m}},\\
0.5,&k\in\mathcal Q_{\mathrm{u}},\\
0,&\text{otherwise}.
\end{cases}$}
\label{eq:soft-existence-target}
\end{equation}
Only hard positives in $\mathcal Q_{\mathrm{p}}$ contribute query-wise
regression targets.

For hard targets, sigmoid focal loss ($\operatorname{FL}$) downweights
well-classified positives and negatives. For both hard and soft targets,
we weight binary cross-entropy ($\operatorname{BCE}$) with $\gamma=2$
and $\alpha=0.25$. Given the existence logit $z_k$ and
$\hat e_k=\operatorname{sigmoid}(z_k)$, the per-query loss is
\begin{equation}
\begin{aligned}[b]
\operatorname{FL}_{\gamma,\alpha}(z_k,y_k)
&=\operatorname{BCE}(z_k,y_k)\,[\alpha y_k+(1-\alpha)(1-y_k)]\\
&\quad{}\times[y_k(1-\hat e_k)+(1-y_k)\hat e_k]^\gamma.
\end{aligned}
\label{eq:soft-focal-loss}
\end{equation}
We sum the loss over all supervised queries $k$ in the batch, including
negatives. Following RetinaNet~\cite{Lin2017Focal}, we normalize by the
number of hard positives.
\begin{equation}
\mathcal L_{\mathrm{exist}}=
\frac{\sum_k
\operatorname{FL}_{\gamma,\alpha}(z_k,y_k)}
{\max\{\lvert\mathcal Q_{\mathrm{p}}\rvert,1\}}.
\label{eq:existence-loss}
\end{equation}
This keeps the weight of each hard positive independent of the number
of negative and soft-target queries.
We use all eligible GT boxes in the final base-training stage and during
temporal fine-tuning, while retaining soft targets for ambiguous radar
clusters.


\section{Experiments}\label{sec:experiments}

\subsection{Experimental Protocol and Setup}\label{subsec:experimental_and_setup}

\noindent\textbf{Dataset and Protocol.}
We use the official splits of nuScenes~\cite{Caesar2019nuScenes} and VoD~\cite{Palffy2022ViewOfDelft}.
On nuScenes, we train PART using box annotations for the eight movable
classes in the official detection benchmark (car, truck, bus, trailer,
construction vehicle, pedestrian, motorcycle, and bicycle). On VoD, we
use the three official detection classes (Car, Pedestrian, and Cyclist).
On nuScenes, the devkit estimates reference velocities from finite differences
of GT box centers across neighboring frames. VoD provides box tracks and
categorical motion states. Following the nuScenes devkit's use of tracked
box centers, we derive VoD reference velocities by fitting the centers in the
odometry frame with OLS over a centered $1.0$~s window.
These velocities provide supervision and evaluation references for our models.
All methods follow the same class-agnostic protocol. The dynamic GT pool
requires a valid ground-plane speed above $0.5$~m/s and a center within the dataset's region of interest.
The default score cutoff for fixed-threshold
metrics is $0.50$. For FCOS3D~\cite{wang2021fcos3d} and PGD~\cite{wang2021pgd} from MMDetection3D~\cite{mmdet3d2020},
we retain their earlier nuScenes evaluation cutoffs of $0.25$ and $0.10$,
respectively.

\noindent\textbf{Metrics.}
To assess moving-object detection across categories, we match predictions
to GT without using predicted semantic labels. We compute CA-AP by
sweeping all distinct exported scores and
integrating the resulting precision envelope over recall.
Mean average surface translation error (mASTE) measures the distance from
a representative point to the GT box perimeter in BEV. We use PART's surface
prediction directly and, for box-based detectors, select the point on the
predicted box's continuous BEV perimeter closest to the evaluation-frame
origin. Mean average translation error (mATE) and mAVE measure
Euclidean errors in object center and ground-plane
velocity, respectively. 

\noindent\textbf{Implementation Details.}
For learned baselines on both datasets, we run inference directly with
the publicly released dataset-specific checkpoints.
We train single-frame PART for 30 epochs using Adam and a one-cycle schedule
that peaks at a learning rate of $1.2\times10^{-3}$. Base training uses GT
sampling, random flipping, rotation, scaling, and GT masking with
probability $0.5$. Radar augmentation includes radial perturbation
of sampled objects, random removal of up to $50\%$ of their returns, and
point-wise radial Gaussian noise with a standard deviation of $0.5$~m.
We disable GT sampling and masking for the final five epochs.

Starting from the epoch-30 checkpoint, we fine-tune PART++ for eight epochs
with AdamW. In epochs 31--32, we freeze the single-frame detector to preserve
its learned representation while training temporal fusion and the geometric
offset. In epochs 33--38, we unfreeze the last decoder layer and the
prediction heads so they can adapt to the added motion cues. We use peak learning rates of $10^{-4}$ for the new parameters and
$2\times10^{-6}$ for the unfrozen detector parameters. Both
single-frame training and fine-tuning use batches of eight and weight decay
of $0.01$, with zero decay on the geometric offset. For fine-tuning, we
process the frames of each unaugmented scene in chronological order with
GT sampling and masking disabled.

\subsection{Evaluation on nuScenes}\label{subsec:evaluation_on_nuscenes}

\noindent\textbf{Overall Comparison.}
Table~\ref{tab:overall} compares methods on 17,358 eligible moving-object
observations from the standard nuScenes validation pool. PART and PART++
achieved the two highest CA-AP scores and the two lowest mASTE and mAVE
values among the radar, lidar, camera, and fusion methods in the table.
With radar-only input and 1.1 million parameters, PART reached $0.8881$ CA-AP,
$4.08$ percentage points above BEVFusion. Relative to raw DAQI proposals, PART gained $14.56$
percentage points in CA-AP and reduced mASTE from $0.5294$ to $0.3390$~m,
reflecting the benefit of learned proposal scoring and refinement.

PART++ adds about 0.1 million parameters for STMR.
It reached $0.8896$ CA-AP and reduced mAVE from $0.7396$ to $0.6972$~m/s,
a $5.7\%$ reduction.
BEVFusion achieved the lowest mATE, consistent
with lidar's denser sampling of object geometry.

\begin{table}[!t]
\centering
\footnotesize
\setlength{\tabcolsep}{2.3pt}
\renewcommand{\arraystretch}{1.12}
\caption{Overall Comparison of Class-Agnostic Detection on nuScenes}
\label{tab:overall}
\begin{threeparttable}
\begin{tabular}{@{}lcccccc@{}}
\toprule
\textbf{Method} & \textbf{Params.} & \textbf{Input} &
CA-AP$\uparrow$ & mASTE$\downarrow$ & mATE$\downarrow$ & mAVE$\downarrow$ \\
\midrule
CenterPoint~\cite{Yin2021CenterPoint} & 23\,M & L & 0.7536 & 0.5208 & 1.1292 & 1.0777 \\
VoxelNeXt~\cite{chen2023voxenext} & 31\,M & L & 0.7984 & 0.4766 & 1.0959 & 0.9747 \\
TransFusion-L~\cite{Bai2022Transfusion} & 32\,M & L & 0.8265 & 0.4497 & \underline{1.0034} & 1.1411 \\
\midrule
FCOS3D~\cite{wang2021fcos3d} & 55\,M & C & 0.5992 & 0.8752 & 1.9453 & 3.2410 \\
PGD~\cite{wang2021pgd} & 56\,M & C & 0.5566 & 0.8417 & 1.7441 & 3.0365 \\
PETR~\cite{liu2022petr} & 83\,M & C & 0.5387 & 1.4801 & 1.8370 & 2.7957 \\
\midrule
BEVFusion~\cite{Liu2023BEVFusion} & 157\,M & LC & 0.8473 & 0.4228 & \textbf{0.9049} & 1.1482 \\
LiRaFusion~\cite{Song2024LiRaFusion} & 23\,M & LR & 0.8401 & 0.4276 & 1.0221 & 0.9200 \\
CRT-Fusion~\cite{Kim2024CRTFusion} & 81\,M & CR & 0.7655 & 0.8514 & 1.2260 & 1.1821 \\
\midrule
DAQI proposals\tnote{a} & -- & R & 0.7425 & 0.5294 & 1.7810 & 1.5557 \\
PillarNet-R~\cite{Shi2022PillarNet} & 16\,M & R & 0.6720 & 0.4281 & 1.3148 & 1.0190 \\
RadarDistill~\cite{Geonho2024RadarDistill} & 41\,M & (L)R & 0.8339 & 0.3692 & 1.1617 & 0.8907 \\
\midrule
\textbf{PART} & 1.1\,M & R & \underline{0.8881} & \underline{0.3390} & 1.4810 & \underline{0.7396} \\
\textbf{PART++} & 1.2\,M & R & \textbf{0.8896} & \textbf{0.3379} & 1.5404 & \textbf{0.6972} \\
\bottomrule
\end{tabular}
\begin{tablenotes}[flushleft]
\item[] Arrows indicate whether higher ($\uparrow$) or lower ($\downarrow$)
values are better. \textbf{Bold} and \underline{underlining} mark the best
and second-best distinct values in each metric column, respectively.
\item[] Parameter counts (Params.) are in millions (M).
\item[] L, C, and R denote lidar, camera, and radar, respectively.
(L)R denotes lidar-assisted training and radar-only inference.
\item[a] DAQI has no learned parameters. It uses DBSCAN cluster centroids
and mean velocities.
\end{tablenotes}
\end{threeparttable}
\end{table}

\noindent\textbf{Robustness at Night and in Rain.}
We use the official scene descriptions to identify nighttime and rainy
scenes and evaluate their overlap separately. PART++ achieved the highest
CA-AP in all three subsets (Table~\ref{tab:challenging_conditions}).
PART led in recall at night and in rain and tied with PART++ in the
combined subset.

PART++ had its largest CA-AP lead over the best baseline in rain, at
$9.69$ percentage points. It also achieved the lowest mAVE in all three
subsets. Its mAVE was close to the overall value in
Table~\ref{tab:overall} in rain, and lower in both subsets involving night.

RadarDistill had the lowest mASTE at night and PART++ in rain.
In the combined subset, TransFusion-L had the lowest mASTE but recalled
$63.20\%$ of eligible observations, compared with $92.00\%$ for RadarDistill
and $99.20\%$ for both PART variants. The mASTE values therefore describe
different sets of matched objects.

\begin{table*}[!t]
\centering
\footnotesize
\setlength{\tabcolsep}{3pt}
\renewcommand{\arraystretch}{1.12}
\caption{Class-Agnostic Detection at Night and in Rain on nuScenes}
\label{tab:challenging_conditions}
\begin{threeparttable}
\begin{tabular}{lc*{12}{c}}
\toprule
\multirow{2}{*}{\textbf{Method}} & \multirow{2}{*}{\textbf{Input}} &
\multicolumn{4}{c}{\textbf{Night} ($N=1{,}169$)} &
\multicolumn{4}{c}{\textbf{Rain} ($N=2{,}052$)} &
\multicolumn{4}{c}{\textbf{Night and Rain} ($N=125$)} \\
\cmidrule(lr){3-6}\cmidrule(lr){7-10}\cmidrule(lr){11-14}
& & CA-AP$\uparrow$ & Recall$\uparrow$ & mASTE$\downarrow$ & mAVE$\downarrow$
  & CA-AP$\uparrow$ & Recall$\uparrow$ & mASTE$\downarrow$ & mAVE$\downarrow$
  & CA-AP$\uparrow$ & Recall$\uparrow$ & mASTE$\downarrow$ & mAVE$\downarrow$ \\
\midrule
CenterPoint & L & 0.7491 & 0.8392 & 0.3884 & 1.3787 & 0.6654 & 0.7690 & 0.4518 & 0.9560 & 0.5329 & 0.8480 & 0.1720 & 1.6695 \\
VoxelNeXt & L & 0.7814 & 0.8340 & 0.3164 & 1.1635 & 0.7096 & 0.7753 & 0.3623 & 0.8589 & 0.5292 & 0.8560 & 0.1672 & 1.1830 \\
TransFusion-L & L & 0.8502 & 0.6313 & 0.4070 & 1.4370 & 0.7715 & 0.4537 & 0.3388 & 0.9216 & 0.7092 & 0.6320 & \textbf{0.1090} & 0.7269 \\
\midrule
FCOS3D & C & 0.7453 & 0.7322 & 0.6879 & 4.0946 & 0.6485 & 0.7096 & 0.9587 & 3.1477 & 0.7518 & 0.7680 & 0.3827 & 4.2838 \\
PGD & C & 0.7716 & 0.7134 & 0.6708 & 3.8773 & 0.6153 & 0.6720 & 0.8206 & 2.4928 & 0.7332 & 0.7360 & 0.4678 & 2.2085 \\
PETR & C & 0.8129 & 0.7331 & 1.0445 & 3.1603 & 0.5843 & 0.7022 & 1.6146 & 2.6406 & 0.7671 & 0.7360 & 0.8946 & 3.1798 \\
\midrule
BEVFusion & LC & 0.8911 & 0.6775 & 0.4231 & 1.5315 & 0.8077 & 0.5390 & 0.3820 & 1.1816 & 0.8264 & 0.7200 & \underline{0.1128} & 1.1128 \\
LiRaFusion & LR & 0.9175 & 0.8854 & 0.3510 & 1.1238 & 0.8470 & 0.8358 & 0.3699 & 0.7972 & 0.8007 & 0.8960 & 0.1356 & \underline{0.4730} \\
CRT-Fusion & CR & 0.9391 & 0.8546 & 0.4664 & 1.2795 & 0.7857 & 0.8177 & 0.9526 & 1.0791 & 0.9572 & 0.9280 & 0.2380 & 1.0026 \\
\midrule
DAQI proposals & R & 0.8350 & 0.9239 & 0.3888 & 1.4331 & 0.8289 & 0.8728 & 0.5219 & 1.8300 & 0.9203 & \underline{0.9600} & 0.4853 & 1.2775 \\
PillarNet-R & R & 0.7354 & 0.6168 & 0.3494 & 0.9508 & 0.6491 & 0.5180 & 0.3974 & 0.9967 & 0.6954 & 0.6240 & 0.1609 & 0.7142 \\
RadarDistill & (L)R & 0.9209 & 0.7998 & \textbf{0.2147} & 0.8942 & 0.8074 & 0.7178 & 0.3466 & 0.8892 & 0.9468 & 0.9200 & 0.2061 & 1.7898 \\
\midrule
\textbf{PART} & R & \underline{0.9669} & \textbf{0.9624} & 0.3108 & \underline{0.5697} & \underline{0.9406} & \textbf{0.9089} & \underline{0.2695} & \underline{0.7677} & \underline{0.9741} & \textbf{0.9920} & 0.2359 & 0.5239 \\
\textbf{PART++} & R & \textbf{0.9672} & \underline{0.9538} & \underline{0.2983} & \textbf{0.5576} & \textbf{0.9439} & \underline{0.8972} & \textbf{0.2600} & \textbf{0.7156} & \textbf{0.9793} & \textbf{0.9920} & 0.2322 & \textbf{0.4635} \\
\bottomrule
\end{tabular}
\begin{tablenotes}[flushleft]
\item[] Input codes and ranking conventions follow Table~\ref{tab:overall}.
\item[] $N$ counts eligible moving-object observations in each subset.
The last subset is the intersection of the first two.
\end{tablenotes}
\end{threeparttable}
\end{table*}

\noindent\textbf{Robustness by Annotated Visibility.}
Table~\ref{tab:annotated_visibility} compares four levels of annotated
camera visibility using matches on the full standard validation pool.
PART and PART++ achieved the two highest CA-AP scores at every visibility
level. LiRaFusion, which combines lidar and radar, achieved the highest
recall in the highest-visibility group, while PART led in the three
lower-visibility groups. In the $0$--$40\%$ group, PART++
reached $0.5815$ CA-AP, $21.18$ percentage points ahead of LiRaFusion,
the strongest learned baseline in this group. PART recalled $61.05\%$
of eligible observations, $11.57$ percentage points above LiRaFusion.
These detections show that radar alone can retain moving-object coverage
when camera visibility is limited. In this group, PART++ also achieved the
lowest mASTE and mAVE. On detections shared with PART, PART++ reduced mAVE
at all four visibility levels.

\begin{table*}[!t]
\centering
\scriptsize
\setlength{\tabcolsep}{1.65pt}
\renewcommand{\arraystretch}{1.12}
\caption{Class-Agnostic Detection by Annotated Camera Visibility on nuScenes}
\label{tab:annotated_visibility}
\begin{threeparttable}
\begin{tabular}{@{}lc*{16}{c}@{}}
\toprule
\multirow{2}{*}{\textbf{Method}} & \multirow{2}{*}{\textbf{Input}} &
\multicolumn{4}{c}{\textbf{Visibility 80--100\%}} &
\multicolumn{4}{c}{\textbf{Visibility 60--80\%}} &
\multicolumn{4}{c}{\textbf{Visibility 40--60\%}} &
\multicolumn{4}{c}{\textbf{Visibility 0--40\%}} \\
\cmidrule(lr){3-6}\cmidrule(lr){7-10}\cmidrule(lr){11-14}\cmidrule(lr){15-18}
& & CA-AP$\uparrow$ & Recall$\uparrow$ & mASTE$\downarrow$ & mAVE$\downarrow$
  & CA-AP$\uparrow$ & Recall$\uparrow$ & mASTE$\downarrow$ & mAVE$\downarrow$
  & CA-AP$\uparrow$ & Recall$\uparrow$ & mASTE$\downarrow$ & mAVE$\downarrow$
  & CA-AP$\uparrow$ & Recall$\uparrow$ & mASTE$\downarrow$ & mAVE$\downarrow$ \\
\midrule
CenterPoint & L & 0.7918 & 0.8518 & 0.4750 & 1.0755 & 0.5102 & 0.7339 & 0.5453 & 1.1016 & 0.3694 & 0.6046 & 0.5455 & 0.9653 & 0.2497 & 0.4645 & 0.8884 & 1.2654 \\
VoxelNeXt & L & 0.8360 & 0.8542 & 0.4086 & 0.9483 & 0.5840 & 0.7345 & 0.4580 & 0.9804 & 0.4444 & 0.6181 & 0.4780 & 0.9064 & 0.2972 & 0.4637 & 1.0377 & 1.4394 \\
TransFusion-L & L & 0.8621 & 0.6153 & 0.3665 & 1.1090 & 0.6322 & 0.3889 & 0.4314 & 1.0392 & 0.4713 & 0.2622 & 0.6143 & 1.3727 & 0.3297 & 0.1508 & 1.0154 & 1.1531 \\
\midrule
FCOS3D & C & 0.6564 & 0.7633 & 0.8059 & 3.3131 & 0.2994 & 0.5810 & 0.9365 & 3.0532 & 0.1576 & 0.3996 & 1.2948 & 3.2804 & 0.0713 & 0.2083 & 1.7691 & 3.2341 \\
PGD & C & 0.6136 & 0.7309 & 0.7851 & 3.0806 & 0.2386 & 0.4901 & 0.8339 & 2.5709 & 0.1246 & 0.3299 & 1.2211 & 3.1050 & 0.0653 & 0.1620 & 1.7744 & 3.2139 \\
PETR & C & 0.5827 & 0.7434 & 1.5789 & 2.8283 & 0.2439 & 0.5406 & 1.4778 & 2.6648 & 0.1282 & 0.3923 & 1.6224 & 2.7263 & 0.0654 & 0.2354 & 1.4558 & 3.1213 \\
\midrule
BEVFusion & LC & 0.8814 & 0.6805 & 0.3598 & 1.1381 & 0.6660 & 0.4576 & 0.4257 & 1.1384 & 0.5097 & 0.3018 & 0.5887 & 1.3055 & 0.3483 & 0.1716 & 0.9928 & 1.2252 \\
LiRaFusion & LR & 0.8664 & \textbf{0.8862} & 0.3807 & 0.8975 & 0.6352 & 0.7789 & 0.4007 & 0.9890 & 0.4894 & 0.6722 & 0.4539 & \underline{0.8195} & 0.3697 & 0.4948 & 0.9357 & 1.1210 \\
CRT-Fusion & CR & 0.8109 & 0.8702 & 0.8636 & 1.1619 & 0.4901 & 0.7021 & 0.7463 & 1.1257 & 0.3144 & 0.5161 & 0.8383 & 1.2577 & 0.2016 & 0.3128 & 1.4049 & 1.7908 \\
\midrule
DAQI proposals & R & 0.7726 & 0.8335 & 0.5738 & 1.6731 & 0.6423 & 0.7806 & 0.5435 & 1.2013 & 0.5330 & 0.6930 & 0.5117 & 1.5604 & 0.3879 & 0.5571 & 0.4463 & 1.2375 \\
PillarNet-R & R & 0.7265 & 0.5493 & 0.3812 & 1.0097 & 0.4324 & 0.3269 & 0.4176 & 0.9511 & 0.2709 & 0.2268 & 0.8072 & 1.2287 & 0.1533 & 0.1237 & 1.0092 & 1.5577 \\
RadarDistill & (L)R & 0.8837 & 0.7757 & 0.3159 & 0.8380 & 0.6475 & 0.5287 & \textbf{0.3554} & 0.8704 & 0.4675 & 0.3746 & 0.4773 & 0.9962 & 0.3041 & 0.2163 & 0.9152 & 1.4395 \\
\midrule
\textbf{PART} & R & \underline{0.9142} & \underline{0.8832} & \textbf{0.2936} & \underline{0.7050} & \underline{0.8068} & \textbf{0.8186} & 0.3930 & \underline{0.6806} & \textbf{0.7309} & \textbf{0.7409} & \underline{0.4230} & 0.8205 & \underline{0.5795} & \textbf{0.6105} & \underline{0.4247} & \underline{0.9677} \\
\textbf{PART++} & R & \textbf{0.9159} & 0.8713 & \underline{0.2952} & \textbf{0.6833} & \textbf{0.8105} & \underline{0.8056} & \underline{0.3821} & \textbf{0.6343} & \underline{0.7291} & \underline{0.7128} & \textbf{0.3962} & \textbf{0.7875} & \textbf{0.5815} & \underline{0.5874} & \textbf{0.4221} & \textbf{0.8358} \\
\bottomrule
\end{tabular}
\begin{tablenotes}[flushleft]
\item[] Input codes and ranking conventions follow Table~\ref{tab:overall}.
\end{tablenotes}
\end{threeparttable}
\end{table*}

\noindent\textbf{Detection Under Incomplete Supervision.}
Annotating every type of moving object is difficult in practice. To test
detection when entire classes are absent from the training labels, we
use the same eight-class PART and PART++ checkpoints as in the main
comparison. Following the class definitions of the official nuScenes
benchmark, we exclude annotations for police vehicles, wheelchairs,
and personal mobility devices from training supervision. For evaluation,
we pool annotated observations of these classes from the training and
validation splits.

PART and PART++ achieved the two highest CA-AP scores
in all three categories (Table~\ref{tab:rare_categories}). They detected
69 and 67 of 70 police-vehicle observations, respectively. Lidar-only
baselines reached $0.8387$--$0.9188$
CA-AP on police vehicles, compared with $0.4366$--$0.6483$ for camera-only
baselines. The shape cues shared by police vehicles and ordinary cars may
help explain the relatively high lidar scores.

Compared with police vehicles, wheelchairs and personal mobility devices
can differ more in shape and appearance from objects in the eight
training classes. Learned baselines had lower recall on both categories.
Despite receiving no box supervision for either category, PART achieved
the highest recall for wheelchairs at $93.46\%$ and for personal mobility
devices at $73.53\%$. PART++ achieved the lowest mAVE in both categories.
On personal mobility, its recall was $60.78\%$ and its mAVE was
$0.8168$~m/s, compared with $0.8627$~m/s for PART.
These results show that PART and PART++, which combine Doppler cues
with UAS, can detect moving objects in all three categories excluded
from box supervision.

\begin{table*}[!t]
\centering
\footnotesize
\setlength{\tabcolsep}{2.25pt}
\renewcommand{\arraystretch}{1.10}
\caption{Rare Moving-Object Detection Under Incomplete Supervision on nuScenes}
\label{tab:rare_categories}
\begin{threeparttable}
\begin{tabular}{@{}lc*{12}{c}@{}}
\toprule
\multirow{2}{*}{\textbf{Method}} & \multirow{2}{*}{\textbf{Input}}
& \multicolumn{4}{c}{\textbf{Police Vehicle} ($N=70$)}
& \multicolumn{4}{c}{\textbf{Wheelchair} ($N=260$)}
& \multicolumn{4}{c}{\textbf{Personal Mobility} ($N=102$)} \\
\cmidrule(lr){3-6}\cmidrule(lr){7-10}\cmidrule(lr){11-14}
& & CA-AP$\uparrow$ & Recall$\uparrow$ & mASTE$\downarrow$ & mAVE$\downarrow$
& CA-AP$\uparrow$ & Recall$\uparrow$ & mASTE$\downarrow$ & mAVE$\downarrow$
& CA-AP$\uparrow$ & Recall$\uparrow$ & mASTE$\downarrow$ & mAVE$\downarrow$ \\
\midrule
CenterPoint & L & 0.8430 & 0.8429 & 0.1878 & 0.8285 & 0.1820 & 0.2692 & 0.3488 & 0.9870 & 0.2334 & 0.3529 & 0.2020 & 1.5141 \\
VoxelNeXt & L & 0.8387 & 0.8571 & \underline{0.1701} & \underline{0.7285} & 0.1301 & 0.1885 & 0.3459 & 0.9356 & 0.2917 & 0.3431 & 0.2071 & 1.0019 \\
TransFusion-L & L & 0.9188 & 0.5857 & \textbf{0.1499} & \textbf{0.7270} & 0.1654 & 0.1038 & 0.4003 & 0.9483 & 0.2332 & 0.0392 & 0.2515 & 2.0573 \\
\midrule
FCOS3D & C & 0.6483 & 0.8143 & 0.6093 & 4.2630 & 0.0433 & 0.1154 & 0.4090 & 1.2067 & 0.2916 & 0.4902 & 0.1796 & 2.8790 \\
PGD & C & 0.6418 & 0.7571 & 0.6434 & 4.0238 & 0.0521 & 0.1462 & 0.4035 & 1.2706 & 0.2374 & 0.4020 & 0.2574 & 2.5733 \\
PETR & C & 0.4366 & 0.7571 & 1.0756 & 3.1830 & 0.0194 & 0.1808 & 0.3854 & 1.2704 & 0.0409 & 0.0980 & \textbf{0.1163} & 2.5603 \\
\midrule
BEVFusion & LC & 0.9199 & 0.6000 & 0.1846 & 0.7573 & 0.1417 & 0.1038 & 0.4208 & 1.0441 & 0.2202 & 0.0588 & 0.4879 & 3.6492 \\
LiRaFusion & LR & 0.6734 & 0.5286 & 0.2498 & 0.8048 & 0.1362 & 0.1346 & 0.3459 & 1.0970 & 0.0451 & 0.0588 & 0.4556 & 3.3412 \\
CRT-Fusion & CR & 0.8036 & 0.9000 & 0.3557 & 0.7484 & 0.0632 & 0.3192 & 0.2509 & 0.8172 & 0.1947 & 0.5294 & 0.1645 & 1.7818 \\
\midrule
DAQI proposals & R & 0.7220 & 0.8571 & 0.5955 & 2.3596 & 0.6303 & 0.8808 & 0.3043 & 0.3735 & 0.2657 & 0.4706 & 0.1331 & 1.3884 \\
PillarNet-R & R & 0.7224 & 0.5857 & 0.3678 & 1.3639 & 0.1015 & 0.0615 & 0.3755 & 1.0852 & 0.1038 & 0.0588 & 0.1686 & 1.0946 \\
RadarDistill & (L)R & 0.8722 & 0.8286 & 0.2841 & 0.9700 & 0.1236 & 0.1000 & \underline{0.1556} & 0.6291 & 0.2634 & 0.0882 & 0.1944 & 2.0839 \\
\midrule
\textbf{PART} & R & \underline{0.9441} & \textbf{0.9857} & 0.2690 & 1.2592 & \textbf{0.8442} & \textbf{0.9346} & \textbf{0.1521} & \underline{0.2711} & \textbf{0.6740} & \textbf{0.7353} & \underline{0.1315} & \underline{0.8627} \\
\textbf{PART++} & R & \textbf{0.9478} & \underline{0.9571} & 0.2583 & 1.1561 & \underline{0.8399} & \underline{0.9231} & 0.1983 & \textbf{0.2476} & \underline{0.6659} & \underline{0.6078} & 0.1373 & \textbf{0.8168} \\
\bottomrule
\end{tabular}
\begin{tablenotes}[flushleft]
\item[] Input codes and ranking conventions follow Table~\ref{tab:overall}.
\item[] $N$ counts eligible moving-object observations in each category
across the training and validation splits.
\end{tablenotes}
\end{threeparttable}
\end{table*}

\subsection{Evaluation on VoD}
\label{subsec:vod_evaluation}

\begin{table*}[!t]
\centering
\footnotesize
\setlength{\tabcolsep}{3.0pt}
\renewcommand{\arraystretch}{1.12}
\caption{Class-Agnostic Detection and Extra-Category Coverage on VoD}
\label{tab:vod_overall}
\begin{threeparttable}
\begin{tabular}{@{}lcc*{5}{c}@{\hspace{8pt}}cc@{}}
\toprule
\multirow{2}{*}{\textbf{Method}} &
\multirow{2}{*}{\textbf{Params.}} &
\multirow{2}{*}{\textbf{Input}} &
\multicolumn{5}{c}{\textbf{Three Standard Classes}} &
\multicolumn{2}{c}{\textbf{Extra-Category Coverage}} \\
\cmidrule(lr){4-8}\cmidrule(lr){9-10}
 & & & CA-AP$\uparrow$ & Recall$\uparrow$ & mASTE$\downarrow$ &
 mATE$\downarrow$ & mAVE$\downarrow$ & \texttt{ride\_other}$\uparrow$ & \texttt{truck}$\uparrow$ \\
\midrule
L4DR~\cite{Huang2025L4DR} & 62.1\,M & LR & \textbf{0.8916} & \underline{0.8136} & \underline{0.1720} & \textbf{0.2620} & N/A & 23/242 & 10/27 \\
\midrule
HGSFusion~\cite{Gu2025HGSFusion} & 65.3\,M & CR & 0.8192 & 0.4791 & 0.1900 & 0.3026 & N/A & 22/242 & 1/27 \\
MSSF-PP~\cite{Liu2025MSSF} & 32.4\,M & CR & 0.7596 & 0.3786 & 0.2549 & 0.4663 & N/A & 6/242 & \underline{15/27} \\
MSSF-VX & 59.6\,M & CR & 0.7700 & 0.5075 & 0.2493 & 0.3421 & N/A & 34/242 & 0/27 \\
\midrule
LEROjD (MSTM)~\cite{Palmer2024LEROjD} & 4.8\,M & (L)R & 0.5352 & 0.1848 & 0.2531 & 0.4558 & N/A & 0/242 & 0/27 \\
LEROjD (Label KD) & 4.8\,M & (L)R & 0.6754 & 0.3652 & \textbf{0.1655} & \underline{0.2766} & N/A & 4/242 & 4/27 \\
LEROjD (Feature KD) & 4.8\,M & (L)R & 0.5618 & 0.3249 & 0.2117 & 0.3666 & N/A & 8/242 & 4/27 \\
RadarNeXt~\cite{Jia2025RadarNeXt} & 1.6\,M & R & 0.7960 & 0.7111 & 0.2602 & 0.3801 & N/A & 52/242 & 12/27 \\
DAQI proposals & -- & R & 0.7838 & \textbf{0.8733} & 0.2273 & 0.7714 & 0.9680 & 82/242 & \textbf{27/27} \\
\midrule
\textbf{PART} & 1.1\,M & R & \underline{0.8338} & 0.8068 & 0.2131 & 0.4093 & \underline{0.9117} & \textbf{127/242} & \textbf{27/27} \\
\textbf{PART++} & 1.2\,M & R & 0.8286 & 0.8111 & 0.2123 & 0.4083 & \textbf{0.6342} & \underline{124/242} & \textbf{27/27} \\
\bottomrule
\end{tabular}
\begin{tablenotes}[flushleft]
\item[] Input codes and ranking conventions follow Table~\ref{tab:overall}.
\item[] Coverage is shown
as matched/eligible observations for each extra category.
\item[] LEROjD uses the multi-stage training method (MSTM) or knowledge
distillation (KD) from labels or features.
\item[] Multi-stage sampling fusion (MSSF) uses PointPillars (PP) or
VoxelNeXt (VX). Both variants use one radar scan. All other methods use five.
\end{tablenotes}
\end{threeparttable}
\end{table*}

\noindent\textbf{Overall Detection and Extra-Category Coverage.}
Table~\ref{tab:vod_overall} compares PART and PART++ with eight detector
configurations that use VoD's 4D radar and with the unrefined DAQI proposals.
With 1.1 million parameters, PART achieves $0.8338$ CA-AP on the standard three
classes, outperforming every radar-only and radar--camera baseline and
exceeding RadarNeXt by $3.78$ percentage points. With 1.2 million parameters,
PART++ reaches $81.11\%$ recall at $0.8286$ CA-AP, only $0.25$ percentage
points below L4DR in recall. L4DR uses 62.1 million parameters and
combines 4D radar with VoD's 64-beam lidar~\cite{Palffy2022ViewOfDelft},
which samples object surfaces more densely than radar. L4DR leads in
CA-AP at $0.8916$ and yields lower center and surface errors than either
PART variant.

The released VoD baselines predict 3D boxes without velocity estimates.
Because VoD's official detection labels omit object velocities, we derive
reference velocities from annotated box tracks
(Section~\ref{subsec:experimental_and_setup}).
For each DAQI proposal, we average the horizontal velocities derived from
the Doppler measurements of its returns. This yields an mAVE of
$0.9680$~m/s. STMR reduces mAVE from
$0.9117$~m/s for single-frame PART to $0.6342$~m/s for PART++, a $30.4\%$
reduction on VoD's 4D radar. In addition, the unrefined DAQI proposals reach $87.33\%$ recall when all proposals
are kept. With learned scoring and refinement, PART raises CA-AP from
$0.7838$ to $0.8338$ and reduces mASTE from $0.2273$ to $0.2131$~m.

VoD's \texttt{ride\_other} category includes covered strollers and small
carts pushed or pulled by pedestrians. Both \texttt{ride\_other} and
\texttt{truck} fall outside the three standard classes used to train PART
and PART++. DAQI, PART, and PART++ each match all 27 eligible moving
truck observations, followed by MSSF-PP with 15 matches.
PART and PART++ rank first and second in \texttt{ride\_other} coverage,
matching 127 and 124 of the 242 eligible observations, respectively.
RadarNeXt leads the external detectors with 52 matches. Both PART
variants still miss nearly half of the \texttt{ride\_other} observations.
Section~\ref{subsec:discussion_pedestrians} examines how DAQI can merge
returns from two nearby pedestrians or from a pedestrian and a cart into
one cluster, leaving only one query for both.

\noindent\textbf{Robustness to Annotated Occlusion.}
Table~\ref{tab:vod_annotated_visibility} reports results by VoD's three
annotated occlusion levels using matches from the full standard validation
pool. L4DR leads in CA-AP and recall for unoccluded objects, and PART
nearly matches its CA-AP under partial occlusion. PART++ achieves the
highest recall among learned detectors in both occluded groups. In the
largely occluded group, PART and PART++ rank first and second in CA-AP at
$0.4649$ and $0.4634$, respectively. Keeping all DAQI proposals yields
higher recall at $75.86\%$ but lower CA-AP at $0.4394$.

PART++ achieves $56.21\%$ recall across all largely occluded observations,
compared with $34.14\%$ for L4DR and $26.90\%$ for RadarNeXt. On the
subset detected by both PART++ and L4DR, however, L4DR localizes object
surfaces more accurately, with an mASTE of $0.1944$~m versus $0.2554$~m
for PART++.
Among the methods that predict velocity,
PART++ has the lowest mAVE at every occlusion level. On observations
detected by both PART and PART++, STMR
reduces mAVE by $25.3$--$34.3\%$ across the three groups.

\begin{table*}[!t]
\centering
\footnotesize
\setlength{\tabcolsep}{2.25pt}
\renewcommand{\arraystretch}{1.12}
\caption{Class-Agnostic Detection by Annotated Occlusion on VoD}
\label{tab:vod_annotated_visibility}
\begin{threeparttable}
\begin{tabular}{@{}lc*{12}{c}@{}}
\toprule
\multirow{2}{*}{\textbf{Method}} & \multirow{2}{*}{\textbf{Input}} &
\multicolumn{4}{c}{\textbf{Unoccluded}} &
\multicolumn{4}{c}{\textbf{Partly Occluded}} &
\multicolumn{4}{c}{\textbf{Largely Occluded}} \\
\cmidrule(lr){3-6}\cmidrule(lr){7-10}\cmidrule(lr){11-14}
& & CA-AP$\uparrow$ & Recall$\uparrow$ & mASTE$\downarrow$ & mAVE$\downarrow$
  & CA-AP$\uparrow$ & Recall$\uparrow$ & mASTE$\downarrow$ & mAVE$\downarrow$
  & CA-AP$\uparrow$ & Recall$\uparrow$ & mASTE$\downarrow$ & mAVE$\downarrow$ \\
\midrule
L4DR & LR & \textbf{0.9372} & \textbf{0.9044} & \textbf{0.1698} & N/A & \textbf{0.7425} & 0.6965 & 0.1602 & N/A & 0.3714 & 0.3414 & \textbf{0.1700} & N/A \\
\midrule
HGSFusion & CR & \underline{0.8772} & 0.5878 & 0.2055 & N/A & 0.5991 & 0.2913 & 0.1667 & N/A & 0.2667 & 0.0483 & \underline{0.2218} & N/A \\
MSSF-PP & CR & 0.8302 & 0.4770 & 0.2132 & N/A & 0.5492 & 0.1958 & 0.2338 & N/A & 0.1751 & 0.0241 & 0.2646 & N/A \\
MSSF-VX & CR & 0.8313 & 0.5894 & 0.2407 & N/A & 0.6567 & 0.4027 & 0.2574 & N/A & 0.1786 & 0.0793 & 0.4171 & N/A \\
\midrule
LEROjD (MSTM) & (L)R & 0.5989 & 0.2404 & 0.2671 & N/A & 0.2652 & 0.0588 & \textbf{0.1046} & N/A & 0.1094 & 0.0483 & 0.3815 & N/A \\
LEROjD (Label KD) & (L)R & 0.7290 & 0.4543 & 0.3440 & N/A & 0.4394 & 0.1812 & \underline{0.1553} & N/A & 0.2541 & 0.0966 & 0.3656 & N/A \\
LEROjD (Feature KD) & (L)R & 0.6294 & 0.4067 & \underline{0.2035} & N/A & 0.2854 & 0.1420 & 0.2157 & N/A & 0.1628 & 0.1172 & 0.4361 & N/A \\
RadarNeXt & R & 0.8338 & 0.7959 & 0.3388 & N/A & 0.5468 & 0.6022 & 0.3404 & N/A & 0.2600 & 0.2690 & 0.2611 & N/A \\
DAQI proposals & R & 0.8366 & \underline{0.8837} & 0.3058 & \underline{1.0825} & 0.6619 & \textbf{0.8813} & 0.2931 & 2.1760 & 0.4394 & \textbf{0.7586} & 0.3648 & \underline{1.2490} \\
\midrule
\textbf{PART} & R & 0.8721 & 0.8568 & 0.2641 & 1.2798 & \underline{0.7424} & 0.7442 & 0.2243 & \underline{1.8903} & \textbf{0.4649} & 0.5414 & 0.2708 & 1.2710 \\
\textbf{PART++} & R & 0.8656 & 0.8571 & 0.2518 & \textbf{0.8680} & 0.7316 & \underline{0.7552} & 0.2290 & \textbf{1.2454} & \underline{0.4634} & \underline{0.5621} & 0.2550 & \textbf{0.9156} \\
\bottomrule
\end{tabular}
\begin{tablenotes}[flushleft]
\item[] Input codes and ranking conventions follow Table~\ref{tab:overall}.
\end{tablenotes}
\end{threeparttable}
\end{table*}

\subsection{Ablation}\label{subsec:ablation_study}

\noindent\textbf{Component Ablation.}
Table~\ref{tab:ablation} compares the single-frame PART model in
Table~\ref{tab:overall} with four variants on nuScenes. We trained each
model for 30 epochs using annotations for the eight standard movable
categories. Rare recall pools observations of police vehicles,
wheelchairs, and personal mobility devices.

Replacing DAQI with scene-independent learned queries led to the largest
drop in CA-AP, from $0.8881$ to $0.0339$. We removed the training distance
gate for this variant to allow queries far from GT boxes to receive
positive supervision. At a score cutoff of $0.20$, mASTE and mAVE reached
$1.4140$~m and $3.7642$~m/s on the standard validation pool. Recall on
rare categories was only $5.32\%$.

Standard cross-attention achieved the highest CA-AP of $0.8891$,
slightly above PART's $0.8881$. With PGCA, PART reduced mASTE from
$0.3610$ to $0.3390$~m and mAVE from $0.7907$ to $0.7396$~m/s.
These results suggest that weighting returns by Doppler consistency
and RCS helps localize object surfaces and estimate velocity.
Removing PWSH increased mASTE to $0.3747$~m.

PART achieved the lowest mASTE and the highest recall on the three rare
categories. Removing UAS reduced this recall from $89.58\%$ to $48.61\%$,
suggesting that UAS helps PART detect moving objects in categories
excluded from box supervision.

\begin{table}[!t]
\centering
\footnotesize
\setlength{\tabcolsep}{3pt}
\renewcommand{\arraystretch}{1.12}
\caption{Component Ablation of PART}
\label{tab:ablation}
\begin{threeparttable}
\begin{tabular}{@{}lcccc@{}}
\toprule
\textbf{Variant} & CA-AP$\uparrow$ & mASTE$\downarrow$ &
mAVE$\downarrow$ & Rare Recall$\uparrow$ \\
\midrule
w/o DAQI\tnote{a} & 0.0339 & 1.4140 & 3.7642 & 0.0532 \\
w/o PGCA & \textbf{0.8891} & 0.3610 & 0.7907 & \underline{0.8912} \\
w/o UAS & 0.8432 & \underline{0.3567} & \textbf{0.6995} & 0.4861 \\
w/o PWSH & 0.8856 & 0.3747 & 0.7669 & 0.8657 \\
\textbf{PART} & \underline{0.8881} & \textbf{0.3390} & \underline{0.7396} & \textbf{0.8958} \\
\bottomrule
\end{tabular}
\begin{tablenotes}[flushleft]
\item[] Ranking conventions follow Table~\ref{tab:overall}.
The prefix w/o identifies the omitted component.
\item[] Rare recall covers the three categories in Table~\ref{tab:rare_categories}.
\item[a] Without DAQI, no predictions matched at $0.50$. The cutoff
for mASTE, mAVE, and rare recall is $0.20$ for this variant and
$0.50$ for the others. CA-AP uses all scores.
\end{tablenotes}
\end{threeparttable}
\end{table}

\noindent\textbf{STMR Ablation.}
Table~\ref{tab:motion_ablation} compares single-frame PART with three
variants that use temporal attention, geometric calibration, or both.
For each dataset, we start all three variants from the same epoch-30
PART checkpoint and fine-tune them on identical batches for eight epochs.
We train only the added components for two epochs, then also update the
last decoder layer and prediction heads for six epochs. This schedule
lets us assess each component by comparing PART++ with the variant
that omits it.
Doppler measures radial velocity directly, but returns with similar LOS
directions weakly constrain tangential motion. We therefore compare the
MAE of tangential velocity on observations detected
by all four models.

On nuScenes, temporal attention alone achieved the highest CA-AP
($0.8901$). PART++ achieved the lowest mASTE, mAVE, and tangential MAE.
Adding temporal attention to geometric calibration reduced mAVE from
$0.7164$ to $0.6972$~m/s and tangential MAE from $0.5250$ to
$0.5144$~m/s. Recall rose from $82.80\%$ to $83.54\%$ but remained
below that of single-frame PART ($84.91\%$).

On VoD, temporal attention alone achieved the highest recall and the
lowest mASTE. Adding geometric calibration reduced tangential MAE by
$37.7\%$, from $0.7612$ to $0.4741$~m/s, close to the minimum of
$0.4712$~m/s with calibration alone. Adding temporal attention to
calibration lowered mAVE from $0.6428$ to $0.6342$~m/s, although CA-AP
fell from $0.8334$ to $0.8286$. With both components, PART++ achieved
the lowest mAVE while nearly matching the recall of temporal attention
alone ($81.11\%$ versus $81.14\%$).

\begin{table}[!t]
\centering
\footnotesize
\setlength{\tabcolsep}{2.4pt}
\renewcommand{\arraystretch}{1.12}
\caption{Ablation of STMR}
\label{tab:motion_ablation}
\begin{threeparttable}
\begin{tabular}{@{}lccccc@{}}
\toprule
\textbf{Variant} & CA-AP$\uparrow$ & Recall$\uparrow$ &
mASTE$\downarrow$ & mAVE$\downarrow$ & Tangential MAE$\downarrow$ \\
\midrule
\multicolumn{6}{l}{\textit{nuScenes}} \\
Base & 0.8881 & \textbf{0.8491} & \underline{0.3390} & 0.7396 & 0.5464 \\
+Temporal & \textbf{0.8901} & 0.8352 & 0.3427 & \underline{0.7121} & 0.5253 \\
+Geometry & 0.8885 & 0.8280 & 0.3395 & 0.7164 & \underline{0.5250} \\
+STMR & \underline{0.8896} & \underline{0.8354} & \textbf{0.3379} & \textbf{0.6972} & \textbf{0.5144} \\
\midrule
\multicolumn{6}{l}{\textit{VoD}} \\
Base & \textbf{0.8338} & 0.8068 & 0.2131 & 0.9117 & 0.7551 \\
+Temporal & 0.8272 & \textbf{0.8114} & \textbf{0.2085} & 0.9042 & 0.7612 \\
+Geometry & \underline{0.8334} & 0.8084 & \underline{0.2115} & \underline{0.6428} & \textbf{0.4712} \\
+STMR & 0.8286 & \underline{0.8111} & 0.2123 & \textbf{0.6342} & \underline{0.4741} \\
\bottomrule
\end{tabular}
\begin{tablenotes}[flushleft]
\item[] Base denotes PART and +STMR denotes PART++. We use the same
checkpoints as in Tables~\ref{tab:overall} and~\ref{tab:vod_overall}.
Rankings follow Table~\ref{tab:overall} within each dataset.
\item[] Tangential MAE measures velocity error perpendicular to the
horizontal LOS from the radar to the GT center. We compute it only
for objects detected by all four variants.
\end{tablenotes}
\end{threeparttable}
\end{table}

\section{Discussion}\label{sec:discussion}

\subsection{Unannotated Moving Objects}\label{subsec:discussion_unannotated}

\begin{figure}[!t]
\centering
\subfloat[Front view of frame 08430.]{
    \includegraphics[height=0.37\columnwidth]{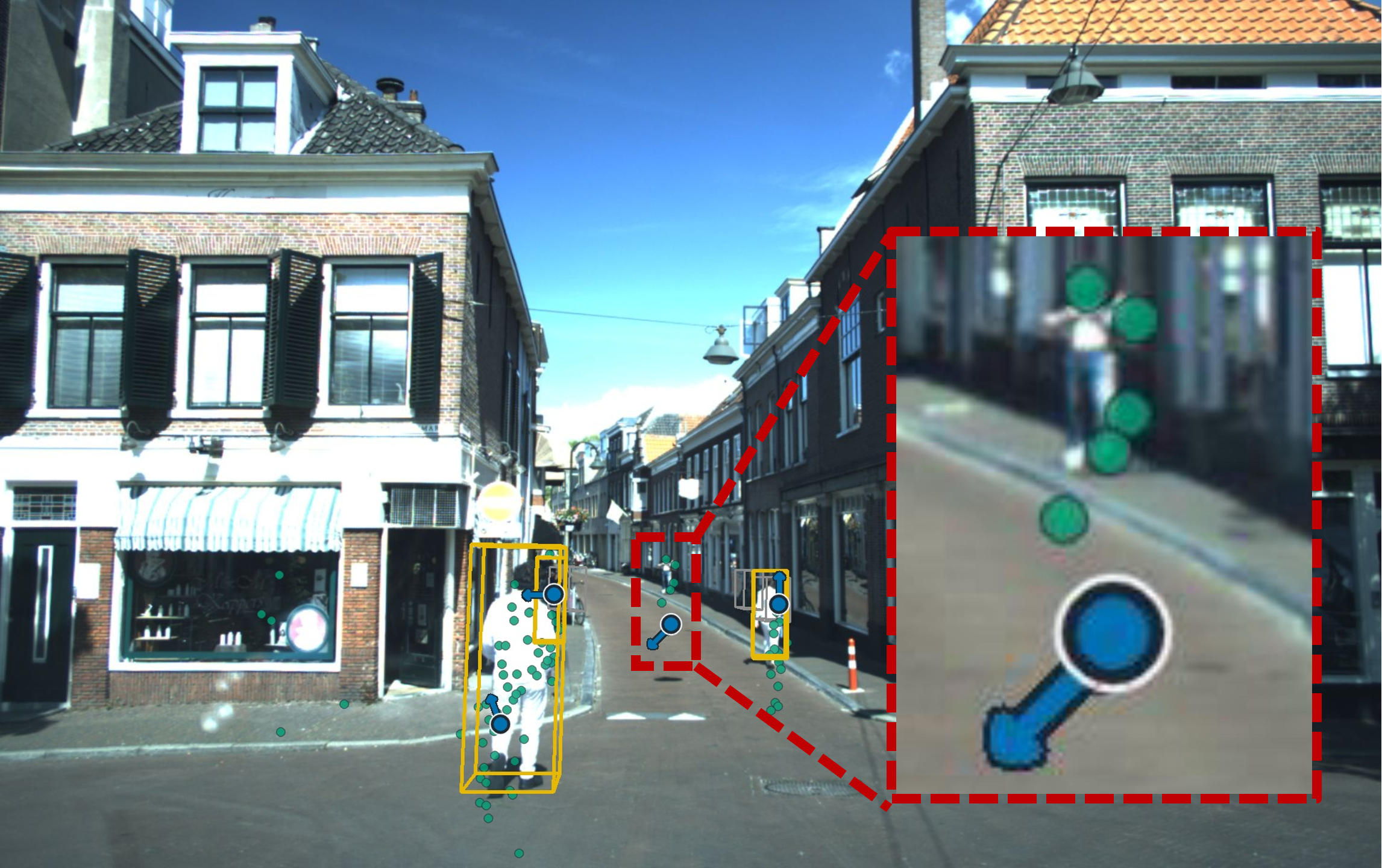}}%
\hfill
\subfloat[BEV of frame 08430.]{
    \includegraphics[height=0.37\columnwidth]{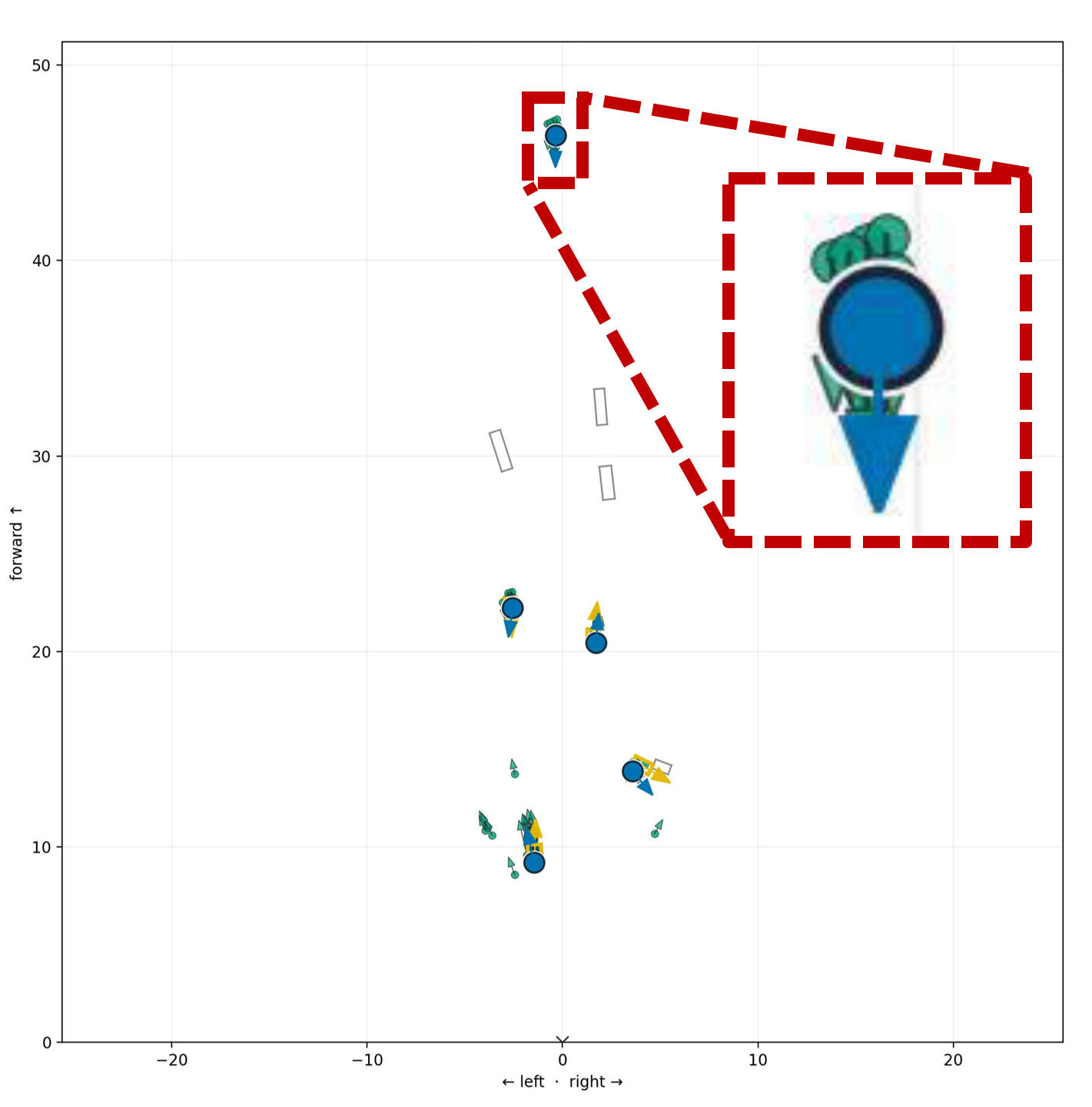}}
\caption{Unannotated moving object in VoD frame 08430.
The blue marker near the center of the roadway shows a PART++
prediction without a matching GT box.}
\label{fig:vod_unannotated}
\end{figure}

During false-positive analysis, we found that PART++ detected moving
objects visible in camera images but missing from the annotations.
Fig.~\ref{fig:qualitative}(i)--(l) and Fig.~\ref{fig:vod_unannotated}
show examples from nuScenes and VoD, respectively. Because we evaluate
against the original annotations, these detections can count as false
positives.

\subsection{Closely Spaced Pedestrians}\label{subsec:discussion_pedestrians}

Resolving nearby pedestrians remains a limitation of DAQI. On the VoD
validation split, 495 of 2,041 eligible pedestrian observations had
another eligible pedestrian within a BEV center distance of 1.5~m.
PART++ detected 224 of these observations ($45.3\%$), compared with
328 ($66.3\%$) for L4DR.
Among the other 1,546 pedestrian observations, PART++ detected 1,303,
compared with 1,247 for L4DR.
For 425 of the 495 close-neighbor observations, the only DAQI proposal
within the matching gate was also the sole proposal for a neighboring
pedestrian within 1.5~m.

\begin{figure}[!t]
\centering
\subfloat[Front view of frame 00378.]{
    \includegraphics[height=0.37\columnwidth]{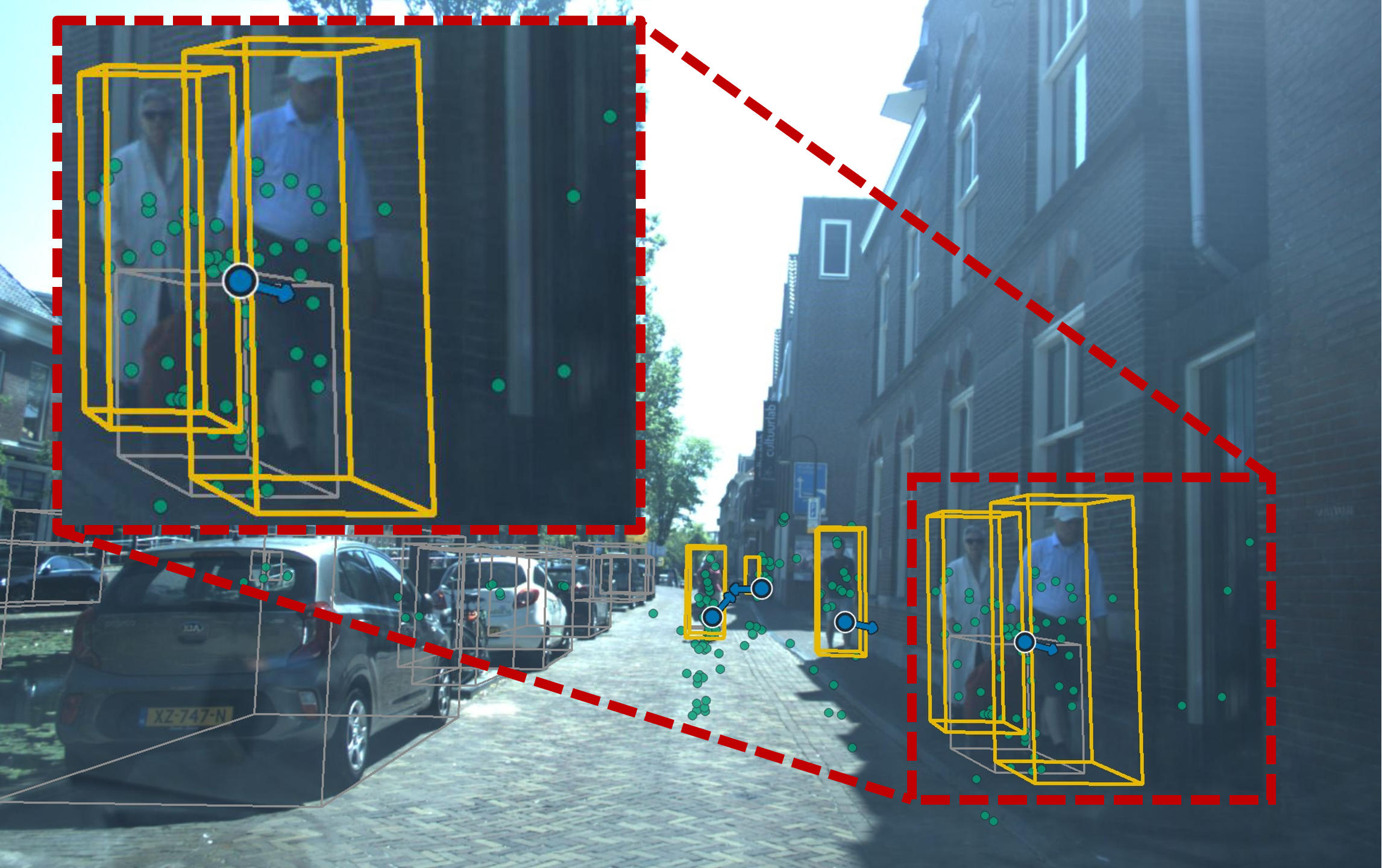}}%
\hfill
\subfloat[BEV of frame 00378.]{
    \includegraphics[height=0.37\columnwidth]{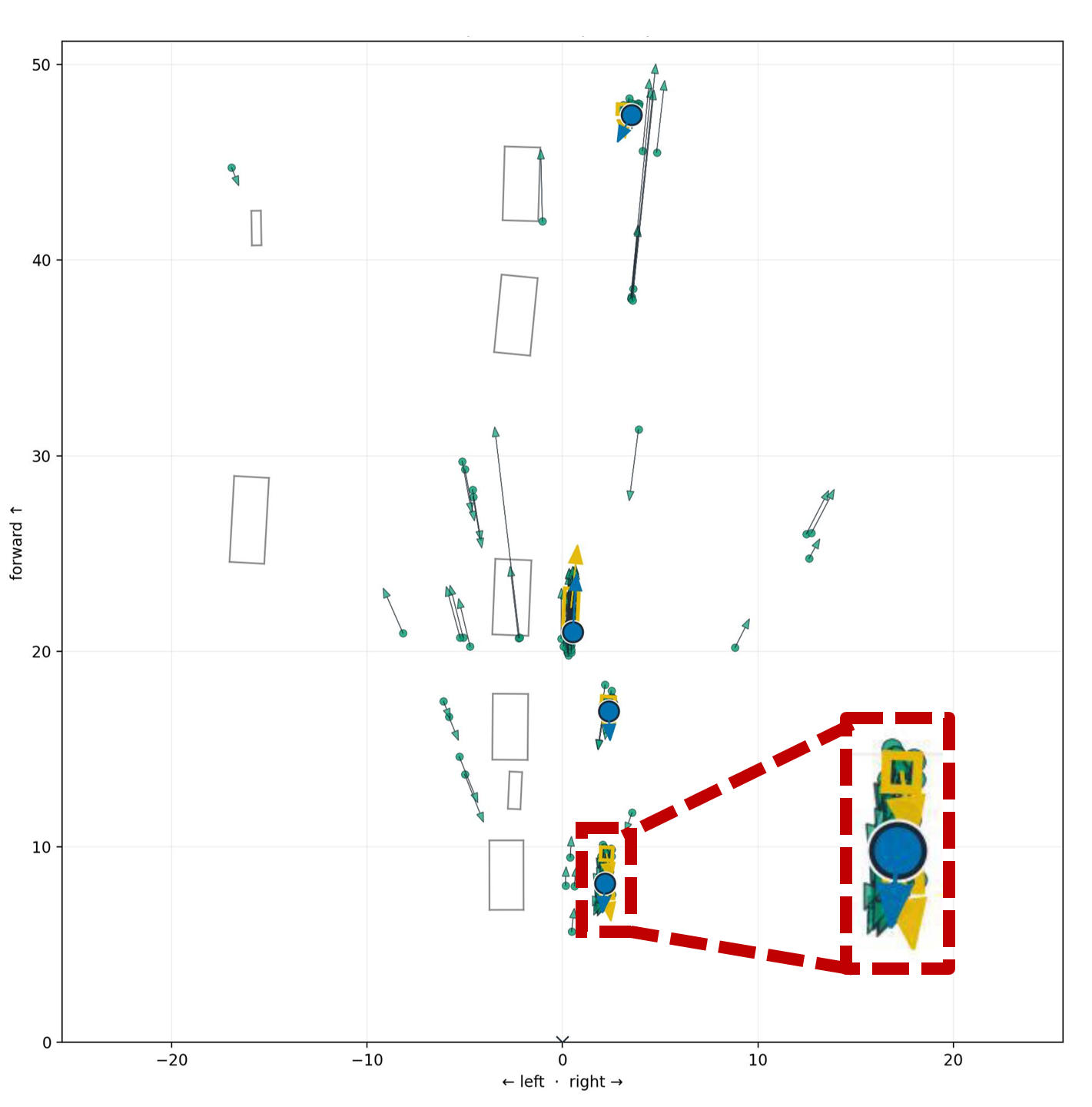}}
\par\smallskip
\subfloat[Front view of frame 08425.]{
    \includegraphics[height=0.37\columnwidth]{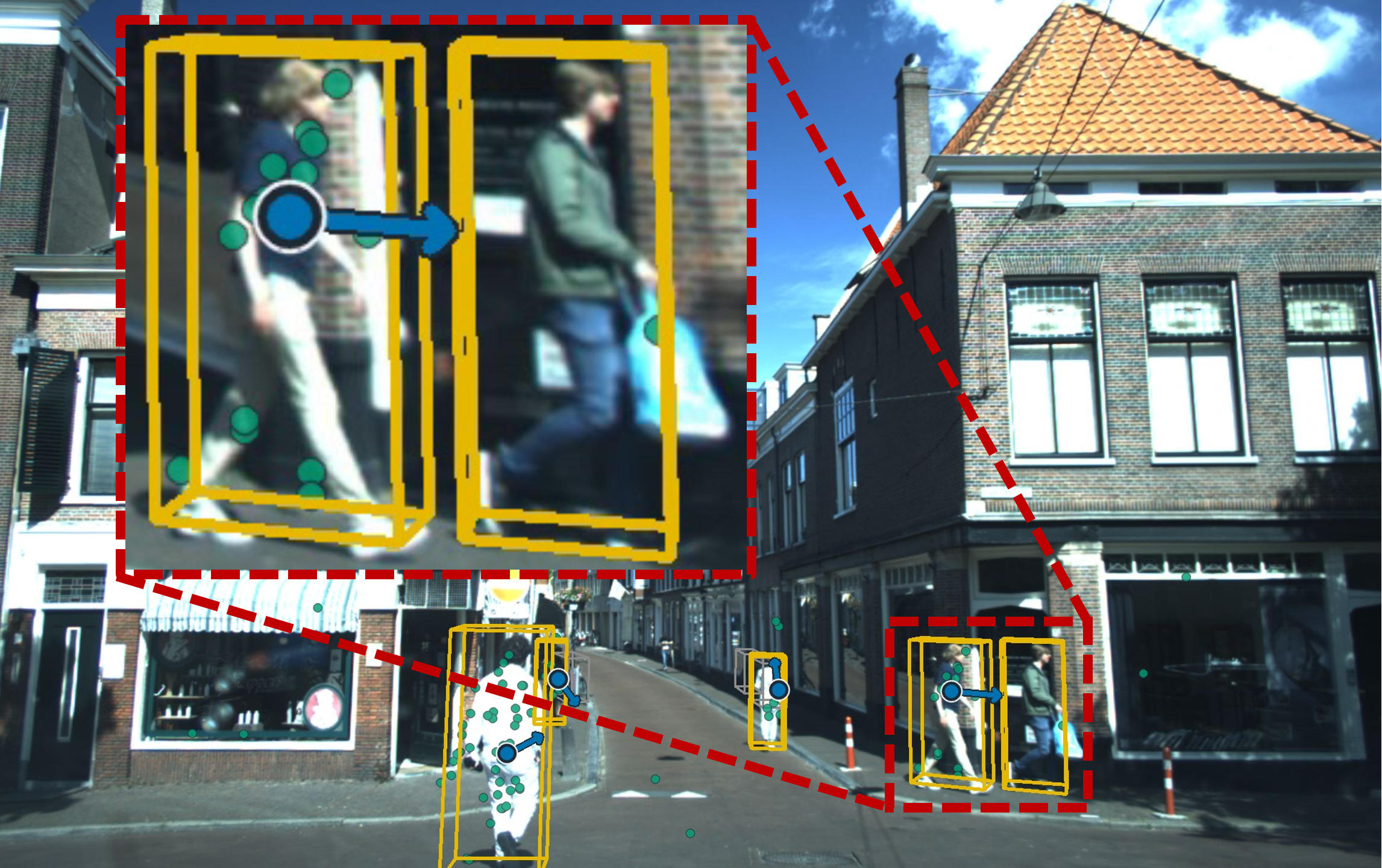}}%
\hfill
\subfloat[BEV of frame 08425.]{
    \includegraphics[height=0.37\columnwidth]{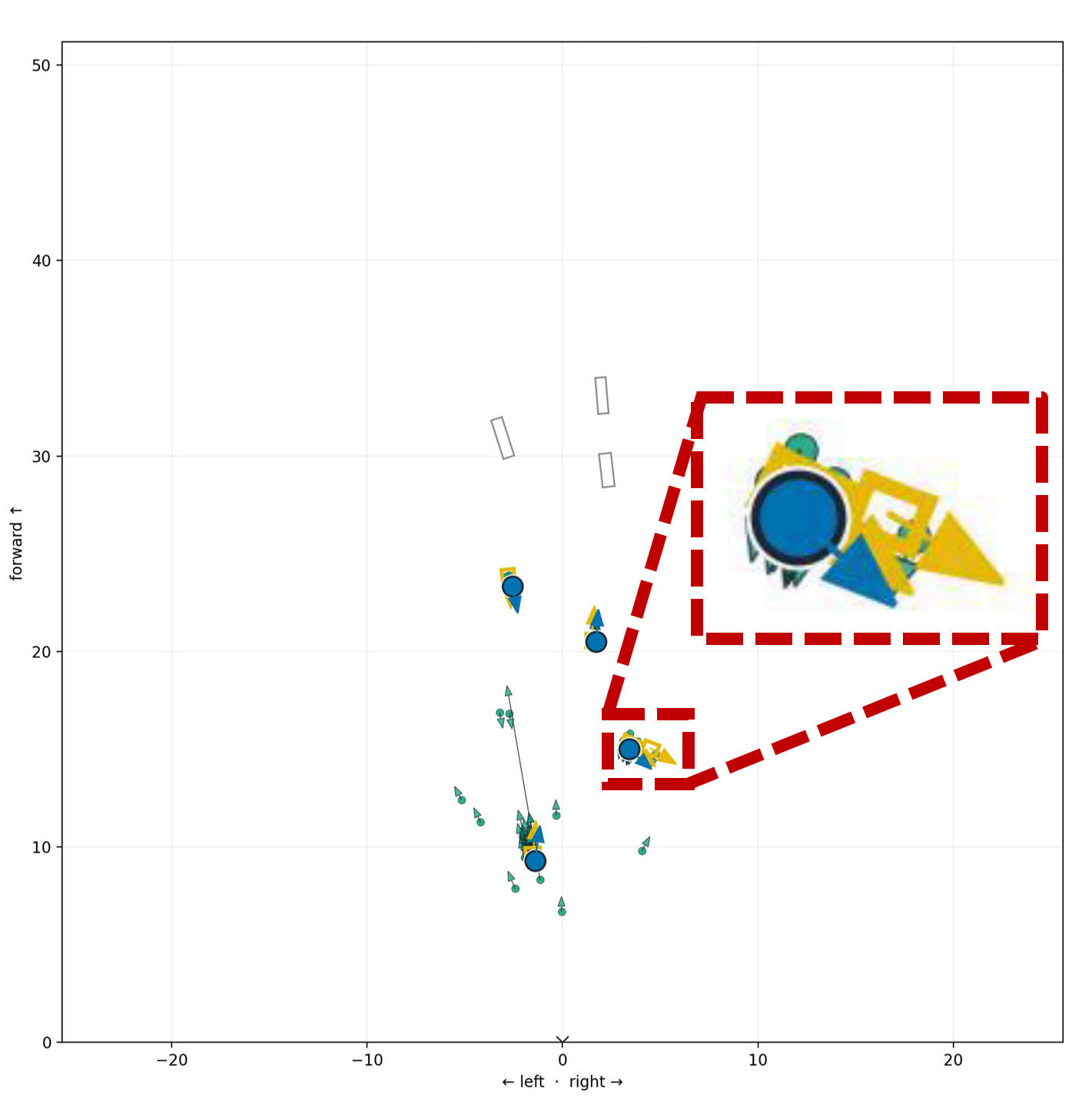}}
\caption{Shared DAQI proposals for nearby pedestrians on VoD. In each
front view, the two pedestrians on the right share a DAQI proposal,
and PART++ produces a single detection for the pair. Yellow boxes mark
moving GT objects. Teal markers show radar returns. Blue markers and
arrows show the surface points and ground-plane velocities predicted by
PART++, respectively.}
\label{fig:vod_pedestrian_pairs}
\end{figure}

When nearby pedestrians have similar measured velocities, their returns
can form a single cluster in DAQI's joint position--velocity space.
Each cluster initializes one query, so a merged cluster can leave one
of the pedestrians without a separate detection.
Fig.~\ref{fig:vod_pedestrian_pairs} shows two such cases in VoD.
The same proposal-sharing pattern occurs for objects moving alongside
pedestrians. For 226 of the 242 eligible \texttt{ride\_other} observations,
one DAQI proposal was the sole candidate within the matching gates of
both the object and an eligible pedestrian within 1.5~m in BEV.
Future work will test whether initializing multiple queries from a single
radar cluster can reduce missed detections of nearby objects without
increasing false positives.

\section{Conclusion}\label{sec:conclusion}

PART++ extends the radar-only PART detector to 4D radar and uses STMR
to refine ground-plane velocity. On both nuScenes and VoD, combining
geometric calibration across sweeps with temporal query attention
yielded lower mAVE than either component alone.
PART and PART++ achieved the two highest CA-AP scores across the night,
rain, and camera visibility subsets on nuScenes and for largely occluded
objects on VoD. In the nuScenes ablations, replacing DAQI led to the
largest drop in CA-AP. PGCA and PWSH improved surface localization,
while UAS increased recall for categories excluded from box supervision.

Our analysis of PART++ errors showed that some apparent false positives
on both datasets corresponded to unannotated moving objects. On VoD,
we also traced some missed detections to cases where DAQI initialized
a single query for two pedestrians moving together. Future work will
examine when multiple queries per cluster can separate nearby objects
without increasing false positives.

\bibliographystyle{IEEEtran}
\bibliography{main}

\begin{thebibliography}{10}
\providecommand{\url}[1]{#1}
\csname url@rmstyle\endcsname
\providecommand{\newblock}{\relax}
\providecommand{\bibinfo}[2]{#2}
\providecommand\BIBentrySTDinterwordspacing{\spaceskip=0pt\relax}
\providecommand\BIBentryALTinterwordstretchfactor{4}
\providecommand\BIBentryALTinterwordspacing{\spaceskip=\fontdimen2\font plus
\BIBentryALTinterwordstretchfactor\fontdimen3\font minus
  \fontdimen4\font\relax}
\providecommand\BIBforeignlanguage[2]{{%
\expandafter\ifx\csname l@#1\endcsname\relax
\typeout{** WARNING: IEEEtran.bst: No hyphenation pattern has been}%
\typeout{** loaded for the language `#1'. Using the pattern for}%
\typeout{** the default language instead.}%
\else
\language=\csname l@#1\endcsname
\fi
#2}}

\bibitem{mao20233d}
J.~Mao, S.~Shi, X.~Wang, and H.~Li, ``{3D} object detection for autonomous
  driving: A comprehensive survey,'' \emph{Int. J. Comput. Vis.}, vol. 131,
  no.~8, pp. 1909--1963, Aug. 2023.

\bibitem{Chen10614862End2End}
L.~Chen, P.~Wu, K.~Chitta, B.~Jaeger, A.~Geiger, and H.~Li, ``End-to-end
  autonomous driving: Challenges and frontiers,'' \emph{IEEE Trans. Pattern
  Anal. Mach. Intell.}, vol.~46, no.~12, pp. 10\,164--10\,183, Dec. 2024.

\bibitem{10377785Robo3D}
L.~Kong, Y.~Liu, X.~Li, R.~Chen, W.~Zhang, J.~Ren, L.~Pan, K.~Chen, and Z.~Liu,
  ``{Robo3D}: Towards robust and reliable {3D} perception against
  corruptions,'' in \emph{Proc. IEEE/CVF Int. Conf. Comput. Vis. (ICCV)}, Oct.
  2023, pp. 19\,937--19\,949.

\bibitem{10197287GLARE}
N.~Gray, M.~Moraes, J.~Bian, A.~Wang, A.~Tian, K.~Wilson, Y.~Huang, H.~Xiong,
  and Z.~Guo, ``{GLARE}: A dataset for traffic sign detection in sun glare,''
  \emph{IEEE Trans. Intell. Transp. Syst.}, vol.~24, no.~11, pp.
  12\,323--12\,330, Nov. 2023.

\bibitem{S2R-Bench}
L.~Wang, G.~Yang, L.~Yang, X.~Zhang, Z.~Song, Y.~Chen, L.~Liu, J.~Gao, Z.~Li,
  Q.~Yang, J.~Li, L.~Wang, W.~Yu, C.~Yang, B.~Xu, W.~Wang, and H.~Liu,
  ``{S2R-Bench}: A sim-to-real evaluation benchmark for autonomous driving,''
  \emph{Sci. Data}, vol.~12, no.~1, Dec. 2025, {Art. no.} 2006.

\bibitem{Yang2020RadarNet}
B.~Yang, R.~Guo, M.~Liang, S.~Casas, and R.~Urtasun, ``{RadarNet}: Exploiting
  radar for robust perception of dynamic objects,'' in \emph{Proc. Eur. Conf.
  Comput. Vis. (ECCV)}, Aug. 2020, pp. 496--512.

\bibitem{Kellner2014DualDoppler}
D.~Kellner, M.~Barjenbruch, J.~Klappstein, J.~Dickmann, and K.~Dietmayer,
  ``Instantaneous full-motion estimation of arbitrary objects using dual
  {Doppler} radar,'' in \emph{Proc. IEEE Intell. Veh. Symp. (IV)}, June 2014,
  pp. 324--329.

\bibitem{Sun2026PART}
Y.~Sun, S.~Li, J.~Shao, and T.~Li, ``If it moves, radar knows: A physics-aware
  radar transformer for class-agnostic moving-object detection,''
  arXiv:2609.02289, Sept. 2026.

\bibitem{Palffy2022ViewOfDelft}
A.~Palffy, E.~Pool, S.~Baratam, J.~F.~P. Kooij, and D.~M. Gavrila,
  ``Multi-class road user detection with {3+1D} radar in the {View-of-Delft}
  dataset,'' \emph{IEEE Robot. Autom. Lett.}, vol.~7, no.~2, pp. 4961--4968,
  Apr. 2022.

\bibitem{Caesar2019nuScenes}
H.~Caesar, V.~Bankiti, A.~H. Lang, S.~Vora, V.~E. Liong, Q.~Xu, A.~Krishnan,
  Y.~Pan, G.~Baldan, and O.~Beijbom, ``{nuScenes}: A multimodal dataset for
  autonomous driving,'' in \emph{Proc. IEEE/CVF Conf. Comput. Vis. Pattern
  Recognit. (CVPR)}, June 2020, pp. 11\,618--11\,628.

\bibitem{Shi2022PVRCNN++}
S.~Shi, L.~Jiang, J.~Deng, Z.~Wang, C.~Guo, J.~Shi, X.~Wang, and H.~Li,
  ``{PV-RCNN++}: Point-voxel feature set abstraction with local vector
  representation for {3D} object detection,'' \emph{Int. J. Comput. Vis.}, vol.
  131, no.~2, pp. 531--551, Feb. 2023.

\bibitem{Yin2021CenterPoint}
T.~Yin, X.~Zhou, and P.~Kr{\"a}henb{\"u}hl, ``Center-based {3D} object
  detection and tracking,'' in \emph{Proc. IEEE/CVF Conf. Comput. Vis. Pattern
  Recognit. (CVPR)}, June 2021, pp. 11\,779--11\,788.

\bibitem{chen2023voxenext}
Y.~Chen, J.~Liu, X.~Zhang, X.~Qi, and J.~Jia, ``{VoxelNeXt}: Fully sparse
  {VoxelNet} for {3D} object detection and tracking,'' in \emph{Proc. IEEE/CVF
  Conf. Comput. Vis. Pattern Recognit. (CVPR)}, June 2023, pp.
  21\,674--21\,683.

\bibitem{wang2021fcos3d}
T.~Wang, X.~Zhu, J.~Pang, and D.~Lin, ``{FCOS3D}: Fully convolutional one-stage
  monocular {3D} object detection,'' in \emph{Proc. IEEE/CVF Int. Conf. Comput.
  Vis. Workshops (ICCVW)}, Oct. 2021, pp. 913--922.

\bibitem{wang2021pgd}
\BIBentryALTinterwordspacing
------, ``Probabilistic and geometric depth: Detecting objects in
  perspective,'' in \emph{Proc. 5th Conf. Robot Learn. (CoRL)}, ser. Proc.
  Mach. Learn. Res., vol. 164, Jan. 2022, pp. 1475--1485. [Online]. Available:
  \url{https://proceedings.mlr.press/v164/wang22i.html}
\BIBentrySTDinterwordspacing

\bibitem{liu2022petr}
Y.~Liu, T.~Wang, X.~Zhang, and J.~Sun, ``{PETR}: Position embedding
  transformation for multi-view {3D} object detection,'' in \emph{Proc. Eur.
  Conf. Comput. Vis. (ECCV)}, Oct. 2022, pp. 531--548.

\bibitem{Liu2023BEVFusion}
Z.~Liu, H.~Tang, A.~Amini, X.~Yang, H.~Mao, D.~L. Rus, and S.~Han,
  ``{BEVFusion}: Multi-task multi-sensor fusion with unified bird's-eye view
  representation,'' in \emph{Proc. IEEE Int. Conf. Robot. Autom. (ICRA)}, May
  2023, pp. 2774--2781.

\bibitem{Song2024LiRaFusion}
J.~Song, L.~Zhao, and K.~A. Skinner, ``{LiRaFusion}: Deep adaptive
  {LiDAR}-radar fusion for {3D} object detection,'' in \emph{Proc. IEEE Int.
  Conf. Robot. Autom. (ICRA)}, May 2024, pp. 18\,250--18\,257.

\bibitem{Kim2024CRTFusion}
J.~Kim, M.~Seong, and J.~W. Choi, ``{CRT-Fusion}: Camera, radar, temporal
  fusion using motion information for {3D} object detection,'' in \emph{Adv.
  Neural Inf. Process. Syst. (NeurIPS)}, vol.~37, Dec. 2024, pp.
  108\,625--108\,648.

\bibitem{Svenningsson2021RadarPointGNN}
P.~Svenningsson, F.~Fioranelli, and A.~Yarovoy, ``{Radar-PointGNN}: Graph based
  object recognition for unstructured radar point-cloud data,'' in \emph{Proc.
  IEEE Radar Conf. (RadarConf)}, May 2021, pp. 1--6.

\bibitem{Ulrich2022KPConvPillars}
M.~Ulrich, S.~Braun, D.~K{\"o}hler, D.~Niederl{\"o}hner, F.~Faion,
  C.~Gl{\"a}ser, and H.~Blume, ``Improved orientation estimation and detection
  with hybrid object detection networks for automotive radar,'' in \emph{Proc.
  IEEE 25th Int. Conf. Intell. Transp. Syst. (ITSC)}, Oct. 2022, pp. 111--117.

\bibitem{Saini2025AttentiveGRU}
L.~Saini, M.~Meuter, H.~Tercan, and T.~Meisen, ``{AttentiveGRU}: Recurrent
  spatio-temporal modeling for advanced radar-based {BEV} object detection,''
  in \emph{Proc. IEEE/CVF Conf. Comput. Vis. Pattern Recognit. Workshops
  (CVPRW)}, June 2025, pp. 2406--2415.

\bibitem{Geonho2024RadarDistill}
G.~Bang, K.~Choi, J.~Kim, D.~Kum, and J.~W. Choi, ``{RadarDistill}: Boosting
  radar-based object detection performance via knowledge distillation from
  {LiDAR} features,'' in \emph{Proc. IEEE/CVF Conf. Comput. Vis. Pattern
  Recognit. (CVPR)}, June 2024, pp. 15\,491--15\,500.

\bibitem{Carion2020DETR}
N.~Carion, F.~Massa, G.~Synnaeve, N.~Usunier, A.~Kirillov, and S.~Zagoruyko,
  ``End-to-end object detection with transformers,'' in \emph{Proc. Eur. Conf.
  Comput. Vis. (ECCV)}, Aug. 2020, pp. 213--229.

\bibitem{Wang2021DETR3D}
\BIBentryALTinterwordspacing
Y.~Wang, V.~C. Guizilini, T.~Zhang, Y.~Wang, H.~Zhao, and J.~Solomon,
  ``{DETR3D}: {3D} object detection from multi-view images via {3D}-to-{2D}
  queries,'' in \emph{Proc. 5th Conf. Robot Learn. (CoRL)}, ser. Proc. Mach.
  Learn. Res., vol. 164, Jan. 2022, pp. 180--191. [Online]. Available:
  \url{https://proceedings.mlr.press/v164/wang22b.html}
\BIBentrySTDinterwordspacing

\bibitem{Mao2021VoxelTransformer}
J.~Mao, Y.~Xue, M.~Niu, H.~Bai, J.~Feng, X.~Liang, H.~Xu, and C.~Xu, ``{Voxel
  Transformer} for {3D} object detection,'' in \emph{Proc. IEEE/CVF Int. Conf.
  Comput. Vis. (ICCV)}, Oct. 2021, pp. 3144--3153.

\bibitem{Fan2022SST}
L.~Fan, Z.~Pang, T.~Zhang, Y.-X. Wang, H.~Zhao, F.~Wang, N.~Wang, and Z.~Zhang,
  ``Embracing single stride {3D} object detector with sparse transformer,'' in
  \emph{Proc. IEEE/CVF Conf. Comput. Vis. Pattern Recognit. (CVPR)}, June 2022,
  pp. 8448--8458.

\bibitem{Misra20213DETR}
I.~Misra, R.~Girdhar, and A.~Joulin, ``An end-to-end transformer model for {3D}
  object detection,'' in \emph{Proc. IEEE/CVF Int. Conf. Comput. Vis. (ICCV)},
  Oct. 2021, pp. 2886--2897.

\bibitem{Zhou2022CenterFormer}
Z.~Zhou, X.~Zhao, Y.~Wang, P.~Wang, and H.~Foroosh, ``{CenterFormer}:
  Center-based transformer for {3D} object detection,'' in \emph{Proc. Eur.
  Conf. Comput. Vis. (ECCV)}, Oct. 2022, pp. 496--513.

\bibitem{Shenga2021CT3D}
H.~Sheng, S.~Cai, Y.~Liu, B.~Deng, J.~Huang, X.-S. Hua, and M.-J. Zhao,
  ``Improving {3D} object detection with channel-wise transformer,'' in
  \emph{Proc. IEEE/CVF Int. Conf. Comput. Vis. (ICCV)}, Oct. 2021, pp.
  2723--2732.

\bibitem{Pang2024RadarMOSEVE}
C.~Pang, X.~Chen, Y.~Liu, H.~Lu, and Y.~Cheng, ``{RadarMOSEVE}: A
  spatial-temporal transformer network for radar-only moving object
  segmentation and ego-velocity estimation,'' in \emph{Proc. AAAI Conf. Artif.
  Intell.}, vol.~38, no.~5, Mar. 2024, pp. 4424--4432.

\bibitem{Ding2023CMFlow}
F.~Ding, A.~Palffy, D.~M. Gavrila, and C.~X. Lu, ``Hidden gems: {4D} radar
  scene flow learning using cross-modal supervision,'' in \emph{Proc. IEEE/CVF
  Conf. Comput. Vis. Pattern Recognit. (CVPR)}, June 2023, pp. 9340--9349.

\bibitem{Zeller2024RadarInstanceTransformer}
M.~Zeller, V.~S. Sandhu, B.~Mersch, J.~Behley, M.~Heidingsfeld, and
  C.~Stachniss, ``{Radar Instance Transformer}: Reliable moving instance
  segmentation in sparse radar point clouds,'' \emph{IEEE Trans. Robot.},
  vol.~40, pp. 2357--2372, 2024.

\bibitem{Zeller2024RadarTracker}
M.~Zeller, D.~{Casado Herraez}, J.~Behley, M.~Heidingsfeld, and C.~Stachniss,
  ``{Radar Tracker}: Moving instance tracking in sparse and noisy radar point
  clouds,'' in \emph{Proc. IEEE Int. Conf. Robot. Autom. (ICRA)}, May 2024, pp.
  16\,170--16\,177.

\bibitem{Hu2018SENet}
J.~Hu, L.~Shen, and G.~Sun, ``Squeeze-and-excitation networks,'' in \emph{Proc.
  IEEE/CVF Conf. Comput. Vis. Pattern Recognit. (CVPR)}, June 2018, pp.
  7132--7141.

\bibitem{Heo2024RoPEViT}
B.~Heo, S.~Park, D.~Han, and S.~Yun, ``Rotary position embedding for vision
  transformer,'' in \emph{Proc. Eur. Conf. Comput. Vis. (ECCV)}, Sept. 2024,
  pp. 289--305.

\bibitem{Ester1996DBSCAN}
\BIBentryALTinterwordspacing
M.~Ester, H.-P. Kriegel, J.~Sander, and X.~Xu, ``A density-based algorithm for
  discovering clusters in large spatial databases with noise,'' in \emph{Proc.
  2nd Int. Conf. Knowl. Discovery Data Mining (KDD)}, Aug. 1996, pp. 226--231.
  [Online]. Available: \url{https://cdn.aaai.org/KDD/1996/KDD96-037.pdf}
\BIBentrySTDinterwordspacing

\bibitem{Lin2017Focal}
T.-Y. Lin, P.~Goyal, R.~Girshick, K.~He, and P.~Doll{\'a}r, ``Focal loss for
  dense object detection,'' in \emph{Proc. IEEE Int. Conf. Comput. Vis.
  (ICCV)}, Oct. 2017, pp. 2999--3007.

\bibitem{mmdet3d2020}
\BIBentryALTinterwordspacing
{MMDetection3D Contributors}, ``{MMDetection3D}: {OpenMMLab} next-generation
  platform for general {3D} object detection,'' GitHub repository, 2020,
  {Accessed: Dec. 18, 2026}. [Online]. Available:
  \url{https://github.com/open-mmlab/mmdetection3d}
\BIBentrySTDinterwordspacing

\bibitem{Bai2022Transfusion}
X.~Bai, Z.~Hu, X.~Zhu, Q.~Huang, Y.~Chen, H.~Fu, and C.-L. Tai,
  ``{TransFusion}: Robust {LiDAR}-camera fusion for {3D} object detection with
  transformers,'' in \emph{Proc. IEEE/CVF Conf. Comput. Vis. Pattern Recognit.
  (CVPR)}, June 2022, pp. 1080--1089.

\bibitem{Shi2022PillarNet}
G.~Shi, R.~Li, and C.~Ma, ``{PillarNet}: Real-time and high-performance
  pillar-based {3D} object detection,'' in \emph{Proc. Eur. Conf. Comput. Vis.
  (ECCV)}, Oct. 2022, pp. 35--52.

\bibitem{Huang2025L4DR}
X.~Huang, Z.~Xu, H.~Wu, J.~Wang, Q.~Xia, Y.~Xia, J.~Li, K.~Gao, C.~Wen, and
  C.~Wang, ``{L4DR}: {LiDAR-4DRadar} fusion for weather-robust {3D} object
  detection,'' in \emph{Proc. AAAI Conf. Artif. Intell.}, vol.~39, no.~4, Apr.
  2025, pp. 3806--3814.

\bibitem{Gu2025HGSFusion}
Z.~Gu, J.~Ma, Y.~Huang, H.~Wei, Z.~Chen, H.~Zhang, and W.~Hong, ``{HGSFusion}:
  Radar-camera fusion with hybrid generation and synchronization for {3D}
  object detection,'' in \emph{Proc. AAAI Conf. Artif. Intell.}, vol.~39,
  no.~3, Apr. 2025, pp. 3185--3193.

\bibitem{Liu2025MSSF}
H.~Liu, J.~Liu, G.~Jiang, and X.~Jin, ``{MSSF}: A {4D} radar and camera fusion
  framework with multi-stage sampling for {3D} object detection in autonomous
  driving,'' \emph{IEEE Trans. Intell. Transp. Syst.}, vol.~26, no.~6, pp.
  8641--8656, June 2025.

\bibitem{Palmer2024LEROjD}
P.~Palmer, M.~Kr{\"u}ger, S.~Sch{\"u}tte, R.~Altendorfer, G.~Adam, and
  T.~Bertram, ``{LEROjD}: Lidar extended radar-only object detection,'' in
  \emph{Proc. Eur. Conf. Comput. Vis. (ECCV)}, Sept. 2024, pp. 379--396.

\bibitem{Jia2025RadarNeXt}
L.~Jia, R.~Guan, H.~Zhao, Q.~Zhao, K.~L. Man, J.~Smith, L.~Yu, and Y.~Yue,
  ``{Radarnext}: lightweight and real-time {3D} object detector based on {4D}
  {mmWave} imaging radar,'' \emph{EURASIP J. Adv. Signal Process.}, vol. 2025,
  no.~1, Dec. 2025, {Art. no.} 65.

\end{thebibliography}

\end{document}